\documentclass{article}
\usepackage{iclr2027_conference,times}
\iclrfinalcopy
\usepackage[T1]{fontenc}
\usepackage[utf8]{inputenc}
\usepackage{amsmath,amssymb,booktabs,tabularx,array,microtype}
\usepackage{graphicx,xcolor,listings,tikz}
\usepackage{pgfplots}
\pgfplotsset{compat=1.18}
\usepackage[most]{tcolorbox}
\usepackage{float}
\usepackage{placeins}
\usepackage{needspace}
\lstdefinestyle{inner}{basicstyle=\ttfamily\fontsize{7.6}{9}\selectfont,backgroundcolor=\color{white},frame=single,rulecolor=\color{figureborder},
  xleftmargin=4pt,xrightmargin=4pt,aboveskip=3pt,belowskip=3pt,breaklines=true,columns=fullflexible,keepspaces=true,upquote=true,
  literate={ℝ}{$\mathbb{R}$}1 {ℕ}{$\mathbb{N}$}1 {ℤ}{$\mathbb{Z}$}1 {⊢}{$\vdash$}1 {≡}{$\equiv$}1 {→}{$\rightarrow$}1 {∣}{$\mid$}1 {∨}{$\lor$}1 {∧}{$\land$}1 {₁}{$_1$}1 {₂}{$_2$}1 {₃}{$_3$}1 {₄}{$_4$}1 {₅}{$_5$}1 {✝}{$\dagger$}1 {√}{$\surd$}1 {≤}{$\le$}1 {≥}{$\ge$}1 {≠}{$\ne$}1 {×}{$\times$}1 {·}{$\cdot$}1 {∀}{$\forall$}1 {∃}{$\exists$}1 {¬}{$\lnot$}1 {↔}{$\leftrightarrow$}1 {⟨}{$\langle$}1 {⟩}{$\rangle$}1 {∈}{$\in$}1 {ℚ}{$\mathbb{Q}$}1 {ℂ}{$\mathbb{C}$}1}
\newtcolorbox{reasoningbox}[1]{breakable,enhanced,colback=figurelight,colframe=figureborder,boxrule=0.4pt,arc=1pt,
  left=6pt,right=6pt,top=4pt,bottom=4pt,fontupper=\small,before upper={\setlength{\parskip}{3pt}},title={#1},title after break={#1 (continued)},fonttitle=\small\bfseries,coltitle=figureink,colbacktitle=figurelight,
  attach boxed title to top left={yshift=-2mm,xshift=4mm},boxed title style={boxrule=0.4pt,colframe=figureborder,arc=1pt}}
\lstdefinestyle{sft}{basicstyle=\ttfamily\fontsize{7.6}{9}\selectfont,frame=single,rulecolor=\color{figureborder},
  backgroundcolor=\color{figurelight},xleftmargin=5pt,xrightmargin=5pt,aboveskip=3pt,belowskip=6pt,
  breaklines=true,breakatwhitespace=true,breakindent=0pt,breakautoindent=false,columns=fullflexible,keepspaces=true,showstringspaces=false,upquote=true,
  literate={ℝ}{$\mathbb{R}$}1 {ℕ}{$\mathbb{N}$}1 {ℤ}{$\mathbb{Z}$}1 {⊢}{$\vdash$}1 {≡}{$\equiv$}1 {→}{$\rightarrow$}1 {∣}{$\mid$}1 {∨}{$\lor$}1 {∧}{$\land$}1 {₁}{$_1$}1 {₂}{$_2$}1 {₃}{$_3$}1 {₄}{$_4$}1 {₅}{$_5$}1 {✝}{$\dagger$}1 {√}{$\surd$}1 {≤}{$\le$}1 {≥}{$\ge$}1 {≠}{$\ne$}1 {×}{$\times$}1 {·}{$\cdot$}1 {∀}{$\forall$}1 {∃}{$\exists$}1 {¬}{$\lnot$}1 {↔}{$\leftrightarrow$}1 {⟨}{$\langle$}1 {⟩}{$\rangle$}1 {∈}{$\in$}1 {ℚ}{$\mathbb{Q}$}1 {ℂ}{$\mathbb{C}$}1}
\lstdefinestyle{prose}{basicstyle=\ttfamily\fontsize{7.6}{9}\selectfont,frame=single,rulecolor=\color{figureborder},
  backgroundcolor=\color{figurelight},xleftmargin=5pt,xrightmargin=5pt,aboveskip=3pt,belowskip=6pt,
  breaklines=true,breakatwhitespace=true,breakindent=0pt,breakautoindent=false,columns=fullflexible,keepspaces=true,showstringspaces=false,upquote=true,
  literate={ℝ}{$\mathbb{R}$}1 {ℕ}{$\mathbb{N}$}1 {ℤ}{$\mathbb{Z}$}1 {⊢}{$\vdash$}1 {≡}{$\equiv$}1 {→}{$\rightarrow$}1 {∣}{$\mid$}1 {∨}{$\lor$}1 {∧}{$\land$}1 {₁}{$_1$}1 {₂}{$_2$}1 {₃}{$_3$}1 {₄}{$_4$}1 {₅}{$_5$}1 {✝}{$\dagger$}1 {√}{$\surd$}1 {≤}{$\le$}1 {≥}{$\ge$}1 {≠}{$\ne$}1 {×}{$\times$}1 {·}{$\cdot$}1 {∀}{$\forall$}1 {∃}{$\exists$}1 {¬}{$\lnot$}1 {↔}{$\leftrightarrow$}1 {⟨}{$\langle$}1 {⟩}{$\rangle$}1 {∈}{$\in$}1 {ℚ}{$\mathbb{Q}$}1 {ℂ}{$\mathbb{C}$}1}
\usetikzlibrary{arrows.meta,positioning}
\usepackage[hidelinks]{hyperref}
\usepackage{url}
\usepackage{upquote}                 
\DeclareUnicodeCharacter{2115}{\ensuremath{\mathbb{N}}}   
\DeclareUnicodeCharacter{2102}{\ensuremath{\mathbb{C}}}   
\DeclareUnicodeCharacter{22A2}{\ensuremath{\vdash}}       
\DeclareUnicodeCharacter{2227}{\ensuremath{\wedge}}       
\DeclareUnicodeCharacter{2192}{\ensuremath{\rightarrow}}  
\DeclareUnicodeCharacter{27E8}{\ensuremath{\langle}}      
\DeclareUnicodeCharacter{27E9}{\ensuremath{\rangle}}      
\DeclareUnicodeCharacter{2081}{\ensuremath{{}_1}}         
\DeclareUnicodeCharacter{2082}{\ensuremath{{}_2}}         
\DeclareUnicodeCharacter{2083}{\ensuremath{{}_3}}         
\newcolumntype{Y}{>{\raggedright\arraybackslash}X}
\newcommand{\NA}{\textemdash}
\colorlet{figureink}{black}
\colorlet{figuremuted}{black!65}
\colorlet{figureborder}{black!30}
\colorlet{figurelight}{black!2}
\definecolor{feedbackblue}{HTML}{1F77B4}
\definecolor{verifygreen}{HTML}{2CA02C}
\definecolor{repairred}{HTML}{D62728}
\definecolor{planpurple}{HTML}{9467BD}
\colorlet{feedbacklight}{feedbackblue!10}
\colorlet{verifylight}{verifygreen!10}
\colorlet{repairlight}{repairred!10}
\colorlet{planlight}{planpurple!10}
\colorlet{feedbackink}{feedbackblue!75!black}
\colorlet{verifyink}{verifygreen!75!black}
\colorlet{repairink}{repairred!75!black}
\colorlet{planink}{planpurple!75!black}
\hypersetup{pdftitle={Formal Theorem Proving with Lean World Models},
  pdfauthor={Lazar Milikic, Etienne Bamas, Vladyslav Shashkov, Rares-Darius Buhai, Radu Vintan, Ola Svensson, Emmanuel Abbe, Viktor Kun\v{c}ak}}
\title{Formal Theorem Proving\\with Lean World Models}
\author{Lazar Milikic\textsuperscript{1,*}, Etienne Bamas\textsuperscript{1,2,*}, Vladyslav Shashkov\textsuperscript{1,2}, Rares-Darius Buhai\textsuperscript{1},\\
\textbf{Radu Vintan\textsuperscript{1}, Ola Svensson\textsuperscript{1}, Emmanuel Abbe\textsuperscript{1,2}, Viktor Kun\v{c}ak\textsuperscript{1}}\\
\textsuperscript{1}EPFL, Lausanne, Switzerland \quad \textsuperscript{2}Apple \quad \textsuperscript{*}Equal contribution\\
\texttt{firstname.lastname@epfl.ch}}
\begin{document}
\maketitle

\begin{abstract}
Most recent neural provers write a whole formal proof before Lean checks it, so they run open-loop: without intermediate observations, a wrong assumption about the proof state can derail the attempt. Many also use informal reasoning distilled from larger, more expensive models before writing Lean proofs. We propose to train a \emph{Lean world model}, where the prover predicts Lean's goal states and error messages alongside its proof steps, learning explicit \emph{Lean-level reasoning} from Lean's feedback rather than from a large LLM teacher. Because it predicts errors, it can repair a proof within the same response, using the failed attempt and its predicted diagnosis. We train 4B and 8B Qwen3 models by supervised fine-tuning on feedback-annotated proofs followed by reinforcement learning (GRPO), and compare them with a standard prover trained through the same stages on targets without Lean annotations. After GRPO, the 8B world-model prover reaches 75.54\% mean pass@32 on miniF2F and 16.35\% on ProofNet, against 70.36\% and 13.93\% for the standard prover. Without informal reasoning, the world-model prover nearly matches the standard prover with distilled reasoning on miniF2F and leads it on ProofNet. As a bonus, the world-model prover can spot many of its own mistakes before Lean checks its proofs. It flags 70.6\% of attempts that Lean rejects on miniF2F (98.5\% precision) and 58.7\% on ProofNet (100\% precision). We release the data and models on Hugging Face\footnote{\href{https://huggingface.co/collections/EPFL-LARA/formal-theorem-proving-with-lean-world-models}{\nolinkurl{https://huggingface.co/collections/EPFL-LARA/}\\\nolinkurl{formal-theorem-proving-with-lean-world-models}}} and the code on GitHub.\footnote{\url{https://github.com/epfl-lara/lean-world-model}}

\end{abstract}

\section{Introduction}

When constructing a formal proof in Lean, users choose the next proof step (called a \emph{tactic}) based on both the proof written so far and the current goal state displayed by the proof assistant. The goal state records the propositions still to be proved and the local hypotheses available for each goal; Lean updates it as tactics are executed~\citep{demoura2021lean}. Tactics can introduce assumptions, rewrite a target, or split a goal into several subgoals. The displayed state lets users see what each tactic has changed and what remains to be proved, without reconstructing that information from a long sequence of earlier steps.

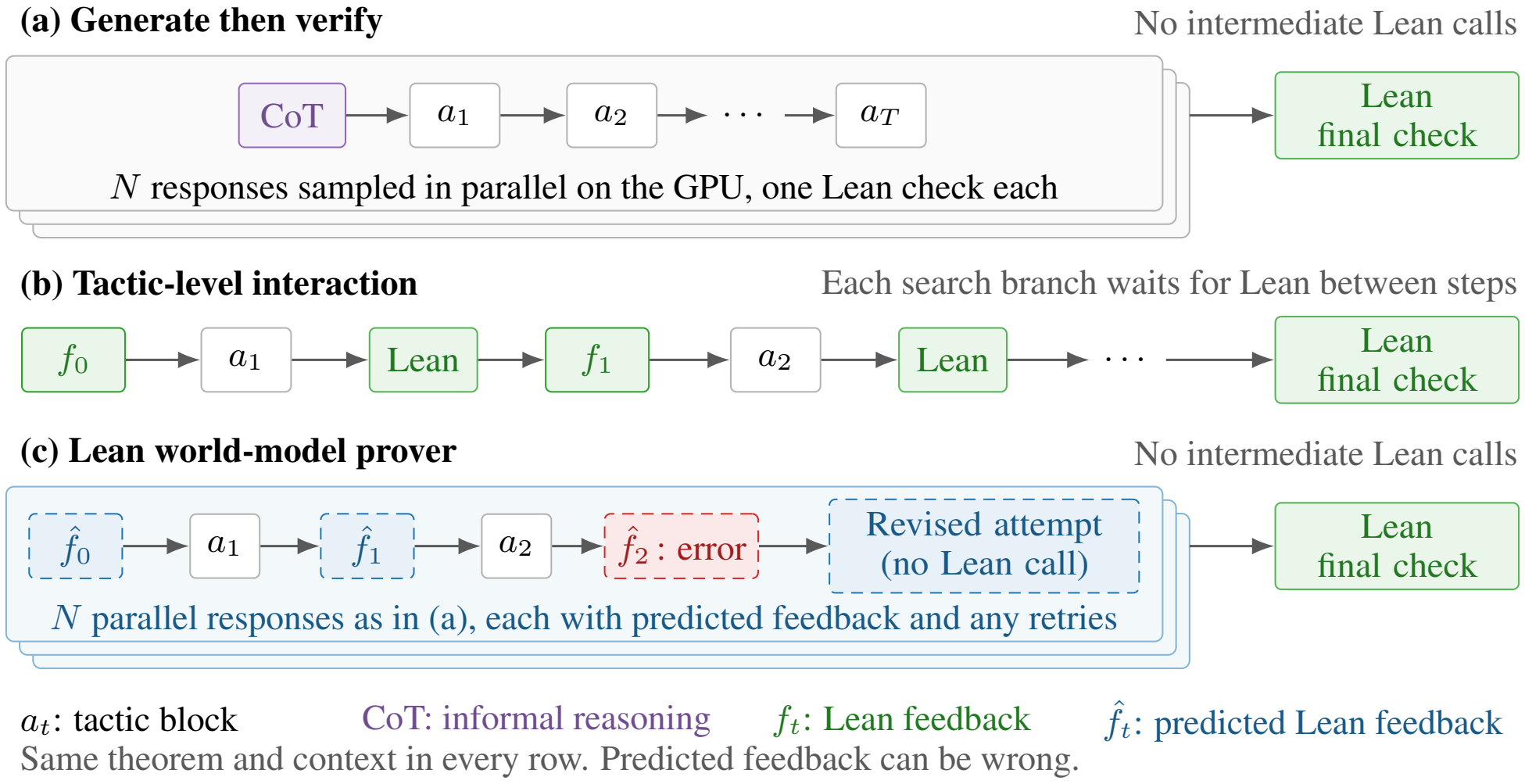
\begin{figure}[t]
\centering
\resizebox{0.93\linewidth}{!}{
\begin{tikzpicture}[x=1cm,y=1cm,font=\small,text=figureink,>=Latex,
  token/.style={draw=figureborder,fill=white,rounded corners=1.5pt,
    minimum height=.57cm,inner sep=3pt,align=center},
  plan/.style={token,draw=planpurple,fill=planlight,text=planink},
  predicted/.style={token,draw=feedbackblue,densely dashed,fill=feedbacklight,text=feedbackink},
  observed/.style={token,draw=verifygreen,fill=verifylight,text=verifyink},
  verifier/.style={token,draw=verifygreen!80,fill=verifylight,text=verifyink,text width=1.96cm},
  flow/.style={->,draw=figuremuted,line width=.6pt},
  responseA/.style={rounded corners=2pt,draw=figureborder,fill=figurelight},
  responseC/.style={rounded corners=2pt,draw=feedbackblue!55,fill=feedbacklight!55}]
\path[use as bounding box] (0,.25) rectangle (13.6,-6.73);

\node[anchor=west,font=\small\bfseries] at (0,0) {(a) Generate then verify};
\node[anchor=east,font=\footnotesize,text=figuremuted] at (13.6,0) {No intermediate Lean calls};
\foreach \d in {.24,.12}
  \draw[responseA] (\d,-.30-\d) rectangle (10.31+\d,-1.68-\d);
\draw[responseA] (0,-.30) rectangle (10.31,-1.68);
\node[plan,minimum width=.95cm] (cot) at (2.55,-.83) {CoT};
\node[token,minimum width=.80cm] (b1) at (4.0,-.83) {$a_1$};
\node[token,minimum width=.80cm] (b2) at (5.4,-.83) {$a_2$};
\node (bmore) at (6.6,-.83) {$\cdots$};
\node[token,minimum width=.80cm] (bT) at (7.8,-.83) {$a_T$};
\foreach \a/\b in {cot/b1,b1/b2,b2/bmore,bmore/bT}
  \draw[flow] (\a) -- (\b);
\node[font=\footnotesize] at (5.15,-1.50)
  {$N$ responses sampled in parallel on the GPU, one Lean check each};
\node[verifier] (finalA) at (12.4,-.83) {Lean\\final check};
\draw[flow] (10.55,-.83) -- (finalA.west);

\node[anchor=west,font=\small\bfseries] at (0,-2.35) {(b) Tactic-level interaction};
\node[anchor=east,font=\footnotesize,text=figuremuted] at (13.6,-2.35) {Each search branch waits for Lean between steps};
\node[observed,minimum width=.92cm] (s0) at (.60,-3.01) {$f_0$};
\node[token,minimum width=.80cm] (a1) at (2.14,-3.01) {$a_1$};
\node[verifier,text width=.75cm] (lean1) at (3.72,-3.01) {Lean};
\node[observed,minimum width=.92cm] (s1) at (5.27,-3.01) {$f_1$};
\node[token,minimum width=.80cm] (a2) at (6.86,-3.01) {$a_2$};
\node[verifier,text width=.75cm] (lean2) at (8.44,-3.01) {Lean};
\node (more) at (10.0,-3.01) {$\cdots$};
\node[verifier] (finalB) at (12.4,-3.01) {Lean\\final check};
\foreach \a/\b in {s0/a1,a1/lean1,lean1/s1,s1/a2,a2/lean2,lean2/more,more/finalB}
  \draw[flow] (\a) -- (\b);

\node[anchor=west,font=\small\bfseries] at (0,-3.84) {(c) Lean world-model prover};
\node[anchor=east,font=\footnotesize,text=figuremuted] at (13.6,-3.84) {No intermediate Lean calls};
\foreach \d in {.24,.12}
  \draw[responseC] (\d,-4.14-\d) rectangle (10.31+\d,-5.52-\d);
\draw[responseC] (0,-4.14) rectangle (10.31,-5.52);
\node[predicted,minimum width=.83cm] (p0) at (.62,-4.67) {$\hat f_0$};
\node[token,minimum width=.62cm] (t1) at (1.95,-4.67) {$a_1$};
\node[predicted,minimum width=.83cm] (p1) at (3.22,-4.67) {$\hat f_1$};
\node[token,minimum width=.62cm] (t2) at (4.55,-4.67) {$a_2$};
\node[predicted,draw=repairred,fill=repairlight,text=repairink,minimum width=1.07cm] (err) at (6.02,-4.67) {$\hat f_2$\,: error};
\node[predicted,text width=2.55cm] (retry) at (8.72,-4.67) {Revised attempt\\(no Lean call)};
\foreach \a/\b in {p0/t1,t1/p1,p1/t2,t2/err,err/retry}
  \draw[flow] (\a) -- (\b);
\node[verifier] (finalC) at (12.4,-4.67) {Lean\\final check};
\draw[flow] (10.55,-4.67) -- (finalC.west);
\node[font=\footnotesize,text=feedbackink] at (5.15,-5.34)
  {$N$ parallel responses as in (a), each with predicted feedback and any retries};

\node[anchor=west,font=\footnotesize] at (0,-6.23) {$a_t$: tactic block};
\node[anchor=west,font=\footnotesize,text=planink] at (3.05,-6.23) {CoT: informal reasoning};
\node[anchor=west,font=\footnotesize,text=verifyink] at (6.7,-6.23) {$f_t$: Lean feedback};
\node[anchor=west,font=\footnotesize,text=feedbackink] at (9.65,-6.23) {$\hat f_t$: predicted Lean feedback};
\node[anchor=west,font=\footnotesize,text=figuremuted] at (0,-6.59)
  {Same theorem and context in every row. Predicted feedback can be wrong.};
\end{tikzpicture}}
\caption{\textbf{Feedback during proof generation.} (a) Generating a complete proof before verification, often preceded by informal chain-of-thought (CoT) reasoning, provides no intermediate Lean observations. (b) Tactic-level interaction conditions each step on Lean's feedback, so each search branch waits for the verifier; independent branches can be batched. (c) The world-model prover predicts feedback within its response and can begin a new attempt after a predicted error. Section~\ref{sec:reasoning} later adds informal reasoning before each attempt.}
\label{fig:paradigms}
\end{figure}

Neural provers differ in how they obtain this state information (Figure~\ref{fig:paradigms}). A common strategy samples many complete proof candidates, checking each script with Lean only after inference is completed. Independent attempts can be batched on GPUs without waiting for Lean between tactics, and reported budgets reach 8,192 attempts per theorem~\citep{lin2025goedelv2,wang2025kimina}. This explores many candidates, but the model must infer the state of its partial proof from context and generated text, without intermediate observations from Lean. Tactic-level provers instead execute proposed steps and use the returned states to guide search and backtracking~\citep{yang2023leandojo,lample2022hypertree}. ReProver, for example, makes a single search attempt per theorem, exploring multiple tactic branches within a ten-minute wall-time limit~\citep{yang2023leandojo}. Within each attempt, every dependent continuation waits for Lean execution on the CPU before generation resumes on the GPU. Predicting feedback within generation offers a way to provide explicit state estimates while sampling proof attempts without intermediate Lean calls.

We train a \emph{Lean world-model prover} to predict the effects of its own tactics: a single language model generates both the tactics and the feedback that Lean would return, so later steps condition on an explicit, approximate account of the proof state. We borrow the term from reinforcement learning (RL), where a world model approximates environment dynamics from observed actions and their consequences \citep{ha2018worldmodels,hafner2023mastering}; here the environment is Lean. Predicting Lean's error messages also enables self-repair: the prover can abandon a failed attempt and start a new proof within the same response, with the failed code and its predicted diagnosis in context; we submit only the last complete code block to Lean (Figure~\ref{fig:repair}).

Informal mathematical planning provides guidance at the level of the argument. Lean-STaR learns informal thoughts before formal steps, DeepSeek-Prover-V2 uses informal reasoning for subgoal decomposition, and Goedel-Prover-V2 trains on proofs paired with reasoning and correction traces \citep{lin2024leanstar,ren2025deepseekproverv2,lin2025goedelv2}. These traces are usually produced by much larger models: DeepSeek-Prover-V2-7B is fine-tuned on rollouts from the reinforcement-learning phase of its 671B counterpart, while Goedel-Prover-V2 uses DeepSeek-Prover-V2 models for its initial supervised data and reports collecting its self-correction data from the 671B model on 144 H100 GPUs \citep{ren2025deepseekproverv2,lin2025goedelv2report}. Producing such traces is therefore a separate and costly stage.

Lean's feedback, by contrast, needs no teacher: our annotator collects goal states and diagnostics in one Lean execution per proof attempt (Section~\ref{sec:feedback-format}). Our supervised fine-tuning (SFT) and Group Relative Policy Optimization (GRPO) stages therefore use only proof and feedback targets, and a later stage adds teacher-written informal plans to selected models (Section~\ref{sec:reasoning}). This lets us ask two questions: can \emph{Lean-level reasoning}, the states and diagnostics the prover learns to predict from Lean, match informal reasoning written by a teacher, and do the two combine?

We train Qwen3 base models on this data by SFT followed by GRPO, and compare world-model provers with a standard prover trained through the same stages on feedback-free targets (Table~\ref{tab:conditions}; Figure~\ref{fig:training}). Our contributions are: \textbf{(1)} a single prover that predicts proof-state and error traces alongside its tactics, enabling self-repair (Section~\ref{sec:method}); \textbf{(2)} a corpus of 2,763,895 feedback-annotated direct proofs and repair histories, plus 111,880 teacher-written reasoning annotations, which we release together with our main model checkpoints (Sections~\ref{sec:data-curriculum} and~\ref{sec:reasoning}); \textbf{(3)} GRPO with Lean-verified rewards combined with an auxiliary feedback loss on Lean-annotated samples and supervised replay (Section~\ref{sec:objective}); \textbf{(4)} after GRPO, the 8B world-model prover outperforms the standard prover, reaching 75.54\% mean pass@32 on miniF2F and 16.35\% on ProofNet against 70.36\% and 13.93\%, and without informal reasoning nearly matches the standard prover with distilled reasoning on miniF2F and leads it on ProofNet (Section~\ref{sec:evaluation}).

\section{Related work}

\paragraph{Feedback during proof generation.} Tactic-level provers call Lean after every proposed tactic \citep{yang2023leandojo,lample2022hypertree}, whereas whole-proof provers such as DeepSeek-Prover-V2, Goedel-Prover-V2, and Kimina-Prover submit only finished proofs, usually written after informal reasoning \citep{ren2025deepseekproverv2,lin2025goedelv2,wang2025kimina}. StepFun-Prover and Leanabell-Prover-V2 call Lean during generation and continue from its output, masking Lean's messages out of the training loss \citep{shang2025stepfun,ji2025leanabellv2}. Our prover instead samples whole responses in parallel without calling Lean, and conditions later steps on the feedback it learns to predict.

\paragraph{Learning from proof states.} PACT co-trains a tactic-level prover on auxiliary tasks extracted from proof terms \citep{han2022pact}. DeepSeek-Prover-V1.5 adds the prediction of tactic-state comments as an auxiliary training task, but continues its truncate-and-resume search from states supplied by Lean \citep{xin2024deepseekprover15}. Chain of States translates an informal proof into intermediate formal states and checks each tactic between consecutive states with Lean \citep{wang2025chainofstates}. ProofOptimizer and Spark-Prover-X1 use tactic and state prediction only as training tasks \citep{gu2026proofoptimizer,zhou2025sparkprover}. Our prover predicts the states and errors that its own tactics produce, acts on a predicted error without calling Lean, and keeps learning these predictions during reinforcement learning from Lean's annotations of its sampled proofs.

\paragraph{Proof repair and self-correction.} Goedel-Prover-V2 trains verifier-guided self-correction, APRIL supervises repairs and natural-language diagnoses given compiler feedback, and Seed-Prover refines proofs over many rounds of Lean feedback \citep{lin2025goedelv2,wang2026repair,chen2025seedprover}; in each, Lean's diagnostic is an input obtained by running the verifier. Without external feedback, language models struggle to correct their reasoning \citep{huang2024cannot}, although reinforcement learning can train such self-correction \citep{kumar2025score}. Our prover predicts its own feedback: Lean is not called between attempts, but the diagnostic that triggers a new attempt is a learned prediction of Lean's message, trained against the real one.

\paragraph{World models.} Language models can serve as world models for planning \citep{hao2023rap}, agents can learn to simulate the outcomes of their actions while reasoning \citep{yu2025dynathink,yu2026dynamind}, action and observation prediction can be co-trained in one model \citep{lu2026paw}, and code models learn to predict execution traces \citep{nye2021scratchpads,cwm2025}. Our prover is a world model with Lean as the environment: one model generates tactics and compact predictions of Lean's feedback that condition later steps. Unlike Dyna-Think and Dyna-Mind, it does not query its environment during generation; unlike RAP, which plans with a frozen model, we train feedback predictions against Lean's output and use Lean-verified reinforcement-learning rewards.

\section{The Lean world-model prover}
\label{sec:method}

\subsection{World model and self-repair}

Tactics in a Lean proof act on the goal state: the goals that remain to be proved, each with its own local hypotheses. We divide a proof attempt into tactic blocks $a_1,\ldots,a_T$, separated by feedback annotations; a block may contain several tactics or source lines. The initial feedback $f_0$ describes the goal state before any tactic runs: the target proposition together with the variables and hypotheses already available. Each later block $f_t$ follows $a_t$ and holds Lean's response to it: the goal state before the next block, together with any diagnostics for the code in $a_t$ (Figure~\ref{fig:paradigms}b). Feedback is derived from the text Lean displays. While it could reproduce that text in full, we use a compact representation that omits unchanged hypotheses from later state blocks (Section~\ref{sec:feedback-format}).

In world-model terms~\citep{ha2018worldmodels,hafner2023mastering}, the environment is Lean, the actions are tactic blocks, and the observations are feedback blocks. Instead of calling Lean during generation, the prover writes predicted feedback $\hat f_t$ and conditions each subsequent tactic block on everything written so far (Figure~\ref{fig:paradigms}c). An attempt has the form
\[
 \hat f_0,\; a_1,\; \hat f_1,\; a_2,\; \ldots,\; a_T,\; [\hat f_T],
\]
where the optional block $\hat f_T$ holds diagnostics for the last tactic block $a_T$. For feedback supervision, the corresponding blocks contain observed feedback $f_t$ collected from Lean. We call these explicit state and diagnostic predictions \emph{Lean-level reasoning}, as distinct from the widely used informal chain-of-thought reasoning about the mathematical argument. A single language model generates both tactics and feedback, with no separate dynamics network or search over predicted states.

\paragraph{Self-repair within one response.}
\label{sec:repair}
Because the world model predicts errors as well as states, it can notice that an attempt has gone wrong and write the diagnostic Lean would report, its \emph{error block}. A predicted error naturally triggers self-repair: the prover closes the Lean code block of the failed attempt and opens a new one for the same declaration, with the failed code and its predicted diagnosis still in context as a record of what went wrong (Figure~\ref{fig:repair}). A self-repair sequence has the schematic form
\[
 \underbrace{\hat f^{(1)}_0,\, a^{(1)}_1,\, \ldots,\, a^{(1)}_{k_1},\, \hat f^{(1)}_{k_1}}_{\text{attempt 1}}
 \longrightarrow
 \underbrace{\hat f^{(2)}_0,\, a^{(2)}_1,\, \ldots,\, a^{(2)}_{k_2},\, \hat f^{(2)}_{k_2}}_{\text{attempt 2}}
 \longrightarrow\cdots\longrightarrow
 \underbrace{\hat f^{(n)}_0,\, a^{(n)}_1,\, \ldots,\, a^{(n)}_{T},\, [\hat f^{(n)}_{T}]}_{\text{attempt } n}
\]
where every attempt but the last ends with a predicted error, each attempt starts with a fresh prediction of the initial state, and the arrows denote generated text, not Lean calls. The prover retries until it completes an attempt without predicting an error or exhausts its output budget, possibly leaving the last attempt unfinished. Only the last complete code block is submitted to Lean (Appendix~\ref{app:protocol}).

Proof repair itself is not new: Goedel-Prover-V2 and APRIL train a model to revise a proof given the failed attempt and the diagnostic returned by Lean \citep{lin2025goedelv2,wang2026repair}. The world-model prover instead predicts the diagnostic itself, with no Lean call (Section~\ref{sec:objective}; Appendix~\ref{app:repair-targets}).

\subsection{Constructing compact feedback blocks}
\label{sec:feedback-format}

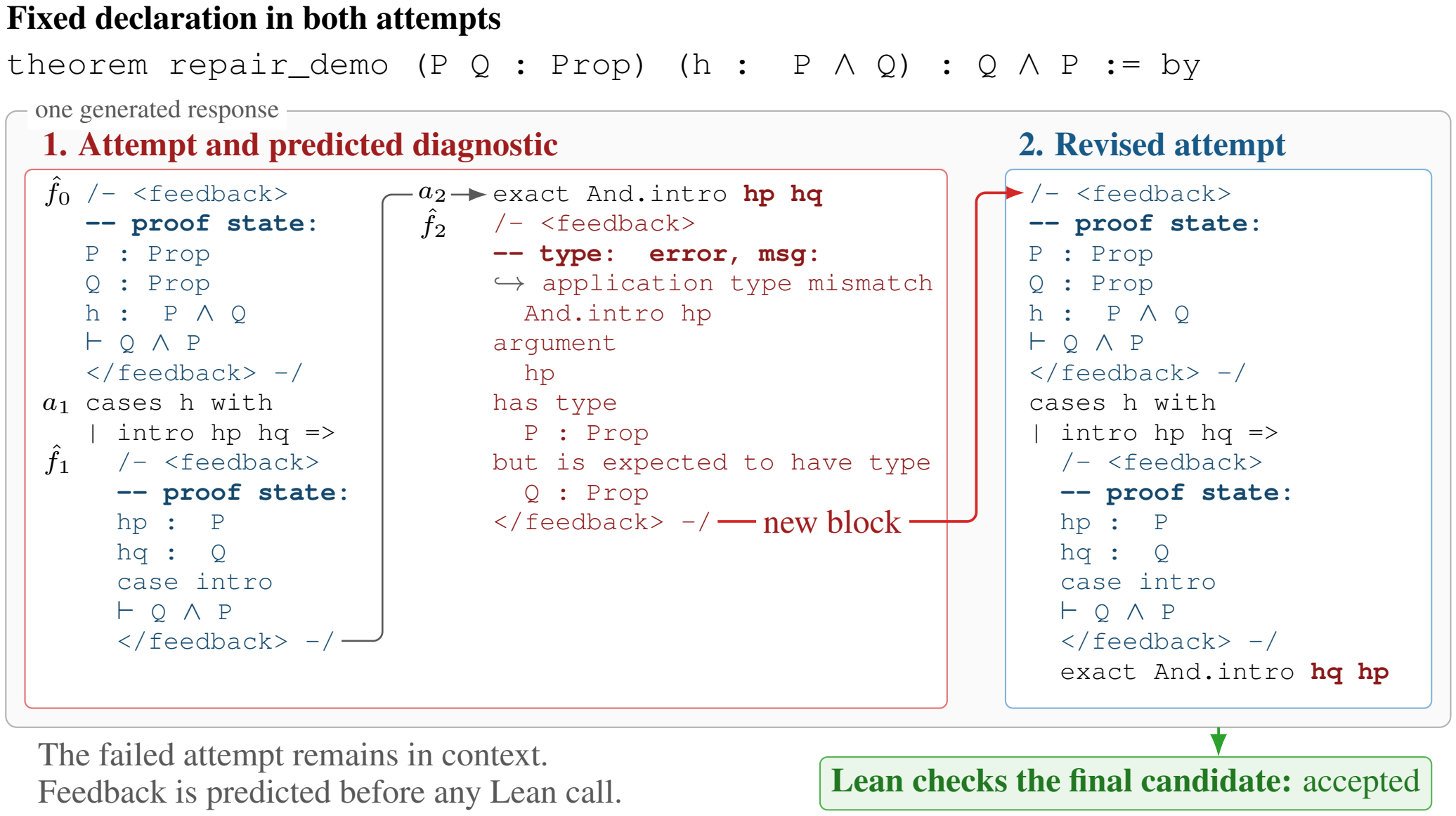
\begin{figure}[t]
\centering
\begin{tikzpicture}[x=1cm,y=1cm,font=\small,text=figureink,>=Latex,
  flow/.style={->,draw=figuremuted,line width=.7pt},
  link/.style={flow,-{Latex[length=5pt,width=3.6pt]},rounded corners=2.5pt},
  code/.style={anchor=north west,inner sep=0,align=left,font=\ttfamily\scriptsize}]
\colorlet{codeblue}{feedbackblue!60!black}
\colorlet{codered}{repairred!65!black}
\def\mlab#1#2{\smash{\llap{\raisebox{#1}{\scriptsize\color{figureink}$#2$}\hspace{.12cm}}}}
\path[use as bounding box] (0,.22) rectangle (13.6,-7.58);
\node[anchor=north west,inner sep=0,align=left] at (0,.10) {
  \textbf{Fixed declaration in both attempts}\\[2pt]
  {\ttfamily\footnotesize theorem repair\_demo (P Q : Prop) (h : P $\land$ Q) : Q $\land$ P := by}};

\draw[rounded corners=3pt,draw=figureborder,fill=figurelight]
  (0,-.90) rectangle (13.6,-6.70);
\node[anchor=west,text=figuremuted,font=\scriptsize,fill=white,inner sep=2pt]
  at (.20,-.90) {one generated response};
\node[anchor=west,font=\small\bfseries,text=repairink] at (.22,-1.24) {1. Attempt and predicted diagnostic};
\node[anchor=west,font=\small\bfseries,text=feedbackink] at (9.41,-1.24) {2. Revised attempt};

\draw[fill=white,draw=repairred!65,rounded corners=2pt] (.18,-1.45) rectangle (8.86,-6.52);
\draw[fill=white,draw=feedbackblue!55,rounded corners=2pt] (9.41,-1.45) rectangle (13.42,-6.52);

\node[code] at (.74,-1.58) {%
  \mlab{0pt}{\hat f_0}\textcolor{codeblue}{/- <feedback>}\\
  \textcolor{codeblue}{\textbf{-{}- proof state:}}\\
  \textcolor{codeblue}{P : Prop}\\
  \textcolor{codeblue}{Q : Prop}\\
  \textcolor{codeblue}{h : P $\land$ Q}\\
  \textcolor{codeblue}{$\vdash$ Q $\land$ P}\\
  \textcolor{codeblue}{</feedback> -/}\\
  \mlab{0pt}{a_1}cases h with\\
  | intro hp hq =>\\
  \mlab{0pt}{\hat f_1}~~\textcolor{codeblue}{/- <feedback>}\\
  ~~\textcolor{codeblue}{\textbf{-{}- proof state:}}\\
  ~~\textcolor{codeblue}{hp : P}\\
  ~~\textcolor{codeblue}{hq : Q}\\
  ~~\textcolor{codeblue}{case intro}\\
  ~~\textcolor{codeblue}{$\vdash$ Q $\land$ P}\\
  ~~\textcolor{codeblue}{</feedback> -/}};
\draw[link,-,line width=.5pt] (3.16,-5.887) -- (3.545,-5.887) -- (3.545,-1.687) -- (3.83,-1.687);
\draw[link,line width=.5pt] (4.19,-1.687) -- (4.535,-1.687);
\node[code] at (4.28,-1.58) {%
  \mlab{.7pt}{a_2}~~exact And.intro \textcolor{codered}{\textbf{hp hq}}\\
  \mlab{-.7pt}{\hat f_2}~~\textcolor{codered}{/- <feedback>}\\
  ~~\textcolor{codered}{\textbf{-{}- type: error, msg:}}\\
  ~~\textcolor{figuremuted}{$\hookrightarrow$}~\textcolor{codered}{application type mismatch}\\
  ~~~~\textcolor{codered}{And.intro hp}\\
  ~~\textcolor{codered}{argument}\\
  ~~~~\textcolor{codered}{hp}\\
  ~~\textcolor{codered}{has type}\\
  ~~~~\textcolor{codered}{P : Prop}\\
  ~~\textcolor{codered}{but is expected to have type}\\
  ~~~~\textcolor{codered}{Q : Prop}\\
  ~~\textcolor{codered}{</feedback> -/}};
\draw[link,draw=repairred] (6.70,-4.763) -- (9.135,-4.763) -- (9.135,-1.670) -- (9.594,-1.670);
\node[font=\footnotesize,text=repairink,fill=white,inner sep=2pt] at (7.78,-4.763) {new block};

\node[code] at (9.62,-1.58) {%
  \textcolor{codeblue}{/- <feedback>}\\
  \textcolor{codeblue}{\textbf{-{}- proof state:}}\\
  \textcolor{codeblue}{P : Prop}\\
  \textcolor{codeblue}{Q : Prop}\\
  \textcolor{codeblue}{h : P $\land$ Q}\\
  \textcolor{codeblue}{$\vdash$ Q $\land$ P}\\
  \textcolor{codeblue}{</feedback> -/}\\
  cases h with\\
  | intro hp hq =>\\
  ~~\textcolor{codeblue}{/- <feedback>}\\
  ~~\textcolor{codeblue}{\textbf{-{}- proof state:}}\\
  ~~\textcolor{codeblue}{hp : P}\\
  ~~\textcolor{codeblue}{hq : Q}\\
  ~~\textcolor{codeblue}{case intro}\\
  ~~\textcolor{codeblue}{$\vdash$ Q $\land$ P}\\
  ~~\textcolor{codeblue}{</feedback> -/}\\
  ~~exact And.intro \textcolor{codered}{\textbf{hq hp}}};

\node[anchor=west,align=left,font=\footnotesize,text=figuremuted] at (.18,-7.16)
  {The failed attempt remains in context.\\Feedback is predicted before any Lean call.};
\node[anchor=north east,draw=verifygreen!80,fill=verifylight,text=verifyink,rounded corners=2pt,
  font=\footnotesize,inner sep=3pt,outer sep=0pt] (finalcheck) at (13.42,-6.98)
  {\textbf{Lean checks the final candidate:} accepted};
\draw[flow,draw=verifygreen] (11.415,-6.70) -- (11.415,-6.98);
\end{tikzpicture}
\caption{\textbf{State prediction and repair within one response.} This constructed example shows two attempts at the same theorem within one generated response. The world-model prover predicts every feedback block itself: after \texttt{cases h} it predicts the new hypotheses and the unchanged goal, then predicts that \texttt{exact And.intro hp hq} fails with a type mismatch, closes the attempt, and proves the theorem in a second attempt with the arguments swapped.}
\label{fig:repair}
\end{figure}

We use the feedback format of \citet{milikic2026leanfeedback}, who train models to predict Lean's feedback for proof-candidate evaluation, and describe it here in full. A feedback block is a Lean comment of the form \texttt{/- <feedback> ... </feedback> -/} that contains a proof state, diagnostics, or both. A state block starts with \texttt{-{}- proof state:}, lists hypotheses (local assumptions) as \texttt{name~:~type}, one per line, then gives each goal's case label (when named) and its target, which begins with $\vdash$ and states what remains to be proved. Diagnostic entries start with \texttt{-{}- type: error, msg:} or \texttt{-{}- type: info, msg:}, followed by Lean's message. Being comments, the blocks do not affect Lean's verification. Figures~\ref{fig:repair} and~\ref{fig:annotated-examples} show them interleaved with proof code.

We annotate each attempt in one Lean run through LeanInteract \citep{poiroux2025leaninteract}. A state block describes the starting state of the tactic that follows it; a diagnostic block follows the tactic that produces its messages. Tactics on the same source line share one state block. We drop warnings and keep errors and informational messages.

Within an attempt, state blocks print only new or changed hypotheses: a name's first occurrence includes its full type, and a later type change prints the new type with the old type in parentheses (Figure~\ref{fig:annotated-examples}a). Unchanged and consumed hypotheses are omitted; case labels and targets are always printed. Each block must therefore be read with the preceding blocks and tactics. This keeps targets shorter than with full states: compact feedback makes a target about 3.3 times as long as the proof alone, against 7.3 times with full states (Table~\ref{tab:feedback-tokens} in Appendix~\ref{app:repair-targets}).

Annotation stops at the first error. The annotated code through the first failing line is the \emph{failed prefix}; that line's diagnostics form the following \emph{error block}, and later code is omitted. Accepted proofs are annotated in full, with no success marker or state block after the last tactic.

\subsection{Training the world model}
\label{sec:objective}

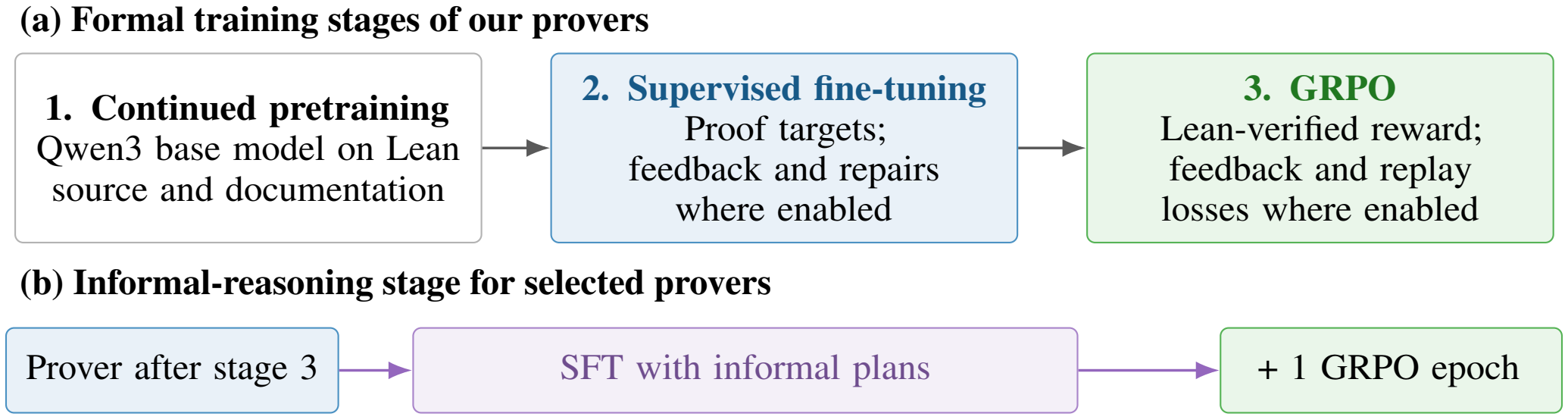
\begin{figure}[!t]
\centering
\begin{tikzpicture}[x=1cm,y=1cm,font=\small,text=figureink,>=Latex,
  stage/.style={draw=feedbackblue!80,fill=feedbacklight,rounded corners=2pt,
    text width=3.72cm,align=center,inner sep=5pt,minimum height=1.65cm},
  reasoningstage/.style={draw=figureborder,rounded corners=2pt,
    align=center,inner sep=5pt,minimum height=.74cm},
  flow/.style={->,draw=figuremuted,line width=.65pt}]
\path[use as bounding box] (0,.20) rectangle (13.6,-3.60);
\node[anchor=west,font=\small\bfseries] at (0,0) {(a) Formal training stages of our provers};
\node[stage,draw=figureborder,fill=white] (cpt) at (2.12,-1.10)
  {\textbf{1. Continued pretraining}\\Qwen3 base model on Lean\\source and documentation};
\node[stage] (sft) at (6.80,-1.10)
  {\textcolor{feedbackink}{\textbf{2. Supervised fine-tuning}}\\Proof targets;\\feedback and repairs\\where enabled};
\node[stage,draw=verifygreen!80,fill=verifylight] (grpo) at (11.48,-1.10)
  {\textcolor{verifyink}{\textbf{3. GRPO}}\\Lean-verified reward;\\feedback and replay\\losses where enabled};
\draw[flow] (cpt) -- (sft);
\draw[flow] (sft) -- (grpo);

\node[anchor=west,font=\small\bfseries] at (0,-2.30) {(b) Informal-reasoning stage for selected provers};
\node[reasoningstage,draw=feedbackblue!80,fill=feedbacklight,text width=2.55cm] (start) at (1.455,-3.04)
  {Prover after stage 3};
\node[reasoningstage,draw=planpurple!80,fill=planlight,text=planink,text width=5.45cm] (reason) at (6.46,-3.04)
  {SFT with informal plans};
\node[reasoningstage,draw=verifygreen!80,fill=verifylight,text width=2.63cm] (rlplus) at (12.10,-3.04) {+ 1 GRPO epoch};
\draw[flow,draw=planpurple] (start) -- (reason);
\draw[flow,draw=planpurple] (reason) -- (rlplus);
\end{tikzpicture}
\caption{\textbf{Training stages.} (a) The three formal stages of each of our provers (Section~\ref{sec:objective}); self-distillation and the GRPO problem selection are described in Appendix~\ref{app:rl-selection}, and all settings in Appendix~\ref{app:training-config}. (b) The additional informal-reasoning stage for selected provers (Section~\ref{sec:reasoning}).}
\label{fig:training}
\end{figure}

\paragraph{Continued pretraining.} The first of our three training stages (Figure~\ref{fig:training}a) adapts the base language model to Lean by next-token prediction on Lean source and documentation (Appendix~\ref{app:training-config}).

\paragraph{Supervised fine-tuning.} SFT teaches the prover to write Lean proofs in its response format by minimizing next-token cross-entropy on the target tokens. Examples are plain prompt--target completions without a chat template (Appendix~\ref{app:sft-examples} shows the templates with examples). SFT examples come in two kinds. In a direct example, the prompt states the problem and the target is the verified proof with its feedback blocks. In a repair example, the prompt includes one or more failed attempts and stops at the line where the latest one fails, and the target begins with the error block for that line and then gives the corrected annotated proof (Appendix~\ref{app:repair-examples}). The second kind teaches self-repair: the model learns to recognize that its attempt has failed, to write Lean's diagnosis itself, and to fix the proof in a new attempt.

\paragraph{Reinforcement learning.} Reinforcement learning rewards proofs accepted by Lean. Let $x$ be the theorem prompt, $y\sim\pi_\theta(\cdot\mid x)$ a complete response sampled from the prover with parameters $\theta$, and $c(y)$ its final proof candidate. We use GRPO, which compares rewards among responses sampled for the same problem \citep{shao2024deepseekmath}, with the reward
\begin{equation}
 r(x,y)=V(x,c(y))-\lambda_{\mathrm{time}}T(x,y)
                    -\lambda_{\mathrm{con}}C(x,y),
 \label{eq:reward}
\end{equation}
where $V(x,c(y))\in\{0,1\}$ indicates whether $c(y)$ proves the original target under the acceptance policy of Appendix~\ref{app:protocol}. $T(x,y)\in\{0,1\}$ marks a candidate whose verification exceeds the time budget, so its correctness remains unresolved; the small penalty $\lambda_{\mathrm{time}}$ discourages exhausting the budget (Appendix~\ref{app:grpo-timeouts}). $C(x,y)\in\{0,1\}$ marks a construction violation in an unsuccessful response, such as an altered declaration or an escape hatch, penalized with $\lambda_{\mathrm{con}}$ (Table~\ref{tab:training-grpo} lists the violations). Ordinary tactic failures incur neither a construction penalty nor a success reward.

We add an auxiliary feedback loss to counteract reinforcement of hallucinated feedback and to keep training the Lean world model during GRPO. Lean ignores comments when verifying a proof, so a rewarded response can contain incorrect state or error predictions. For each sampled candidate with nonempty Lean feedback (Table~\ref{tab:training-aux}), we build a corrected target $z$: we remove its predicted feedback, run Lean on the proof code, and insert the resulting states and diagnostics in the format of Section~\ref{sec:feedback-format}. Thus $z$ keeps the sampled code, through the first failing line for invalid attempts, with its predictions replaced by Lean's annotations, and we train on it by teacher forcing, conditioning each token $z_t$ on the corrected prefix $z_{<t}$ (here $t$ indexes tokens).

The loss scores only the feedback tokens of $z$, at positions $F(z)$, each with a fixed weight $w_t>0$: the error weight if the token's block contains a Lean error message, and the default feedback weight otherwise (Table~\ref{tab:training-aux}). Error blocks receive greater weight because they guide self-repair and are rarer than state blocks, at most one per annotated attempt. We denote the weighted cross-entropy for one annotated target by $\ell_{\mathrm{fb}}(x,z)$ and its expectation over eligible prompt--target pairs by $\mathcal L_{\mathrm{fb}}$:
\begin{equation}
 \ell_{\mathrm{fb}}(x,z)=
 -\frac{\sum_{t\in F(z)} w_t\log\pi_\theta(z_t\mid x,z_{<t})}
 {\sum_{t\in F(z)}w_t},\qquad
 \mathcal L_{\mathrm{fb}}=\mathbb E_{(x,z)}[\ell_{\mathrm{fb}}(x,z)].
\end{equation}
The GRPO loss and the reference-policy KL penalty apply to the entire sampled response $y$, including its predicted feedback, so feedback generation receives both a proof-level reinforcement signal on $y$ and direct Lean supervision on $z$; Appendix~\ref{app:feedback-masking} describes a variant that masks predicted feedback from the policy-gradient loss.

Supervised replay is added to limit drift from SFT behavior and retain the learned response format. It samples direct and repair examples from a saved supervised pool and applies target-token cross-entropy. We call this loss $\mathcal L_{\mathrm{replay}}$ and give it a small, fixed coefficient $\rho$. The combined minimization objective is
\begin{equation}
 \mathcal L=\mathcal L_{\mathrm{GRPO}}+\beta\mathcal L_{\mathrm{KL}}
       +\alpha\mathcal L_{\mathrm{fb}}+\rho\mathcal L_{\mathrm{replay}}.
 \label{eq:jointloss}
\end{equation}
Here, $\mathcal L_{\mathrm{GRPO}}$ is the policy loss, $\mathcal L_{\mathrm{KL}}$ penalizes divergence from the reference policy on generated responses, and $\beta$ and $\alpha$ weight the KL and feedback terms.

\section{Data and provers}
\label{sec:design}

\subsection{Training data}
\label{sec:data-curriculum}

Continued pretraining uses Lean source and documentation from Mathlib and \href{https://github.com/Vilin97/lean-pool}{Lean Pool}, about 130M tokens (Appendix~\ref{app:training-config}). For SFT, we build a shared collection of direct proofs and repair histories for standard and world-model provers. Its main sources are Goedel-Pset-v1 and the Goedel-Prover-V2 SFT corpus \citep{lin2025goedel,lin2025goedelv2}, supplemented by NuminaMath-LEAN \citep{wang2025kimina} and APRIL \citep{wang2026repair}. To expand Goedel-Pset-v1, we initialize the collection with Lean-verified solutions generated by DeepSeek-Prover-V2 \citep{ren2025deepseekproverv2}. Each subsequent round fine-tunes a standard prover for one epoch on the collected proofs, samples four attempts per remaining unsolved problem, and adds newly verified solutions. Collection continues until a round no longer solves a significant number of new problems. Failed attempts and their Lean diagnostics are retained to construct repair histories that end in a verified proof. The collection contains 2,763,895 training examples: 1,884,514 direct proofs and 879,381 repair examples.

We run Lean on the collected code to obtain compact proof-state and diagnostic annotations (Section~\ref{sec:feedback-format}). These annotated examples form the world-model SFT targets. The standard prover, our baseline (Section~\ref{sec:model-comparisons}), is trained on the same proof scripts and repair histories with feedback-free targets (Appendix~\ref{app:repair-targets}). Both provers therefore learn from the same underlying proofs; only the world-model prover learns to generate feedback blocks. Appendix~\ref{app:data} details the sources and the construction of the targets.

After initial SFT, each prover undergoes verified self-distillation, completing stage 2 of Figure~\ref{fig:training}a, followed by GRPO on a prover-specific problem pool; Appendix~\ref{app:rl-selection} describes the self-distillation targets and the GRPO problem selection.

\subsection{Prover variants}
\label{sec:model-comparisons}

All four provers of Table~\ref{tab:conditions} start from Qwen3 base models \citep{yang2025qwen3} (Qwen3-8B-Base or Qwen3-4B-Base, not the post-trained variants) and receive the same continued pretraining on Lean (Figure~\ref{fig:training}a). WM denotes world-model provers and S the standard prover; the number gives the parameter count in billions, and NR denotes no repair supervision. None of the four initially learns informal reasoning. Our baseline, S8, is trained on the same proofs and repair histories as WM8 with the feedback blocks removed, so it writes tactics only, and it omits the feedback and replay losses ($\alpha=\rho=0$ in Equation~\ref{eq:jointloss}). Feedback blocks are removed only from S8's targets: its repair prompts retain Lean's annotations of failed attempts, including the error block, so Lean's diagnosis is available to it. Appendix~\ref{app:sft-examples} gives the prompt and target templates, and Appendix~\ref{app:repair-examples} shows the repair examples. WM8-NR excludes repair examples from initial SFT, self-distillation, and replay, and therefore sees no error-prediction target before GRPO, while retaining feedback prediction and the auxiliary feedback loss. During GRPO, this loss is its only source of error-prediction targets, through Lean's annotations of its own failed candidates. Training settings are in Appendix~\ref{app:training-config}.

\begin{table}[t]
\caption{\textbf{Prover variants.} All four are trained through the stages of Figure~\ref{fig:training}a. ``Repair'' denotes explicit repair supervision; ``Aux.\ losses'' indicates whether both the auxiliary feedback loss and the supervised replay loss are used during GRPO (Section~\ref{sec:objective}).}
\label{tab:conditions}
\centering\small
\begin{tabularx}{\linewidth}{@{}llcccY@{}}
\toprule
ID & Base model & Feedback & Repair & Aux.\ losses & Purpose \\
\midrule
WM8 & Qwen3-8B-Base & Yes & Yes & Yes & Main method \\
WM8-NR & Qwen3-8B-Base & Yes & No & Yes & Repair supervision \\
WM4 & Qwen3-4B-Base & Yes & Yes & Yes & Model scale \\
S8 & Qwen3-8B-Base & No & Yes & No & Standard pipeline \\
\bottomrule
\end{tabularx}
\end{table}

\subsection{Adding informal mathematical reasoning}
\label{sec:reasoning}

We add informal chain-of-thought (CoT) reasoning to WM8 and S8 to test its benefit with and without feedback prediction. Their post-GRPO checkpoints receive reasoning SFT followed by one further GRPO epoch, with the reward and losses of Section~\ref{sec:objective} unchanged (Figure~\ref{fig:training}b; Appendix~\ref{app:training-config}), yielding WM8 + reasoning and S8 + reasoning (Appendix~\ref{app:reasoning-examples} shows the prompts and complete targets of this stage). At inference, the reasoning precedes each proof attempt. We obtain the CoT data by annotating 111,880 training examples with Kimi-K2.7-Code, at a cost of about US\$1,200 (Appendix~\ref{app:annotation}). Unlike Lean feedback, which the verifier returns for every proof attempt at the cost of one Lean execution, these annotations require additional teacher-model inference.

\section{Experimental evaluation}
\label{sec:evaluation}

\subsection{Evaluation protocol}
\label{sec:acceptance}

We evaluate on all 488 problems of miniF2F (244 validation and 244 test problems, mostly from mathematics competitions) and all 371 problems of ProofNet (validation and test; undergraduate mathematics) \citep{zheng2022minif2f,azerbayev2023proofnet}. Appendix~\ref{app:benchmarks} lists the benchmark versions. Acceptance requires the last complete Lean code block of a response to pass Lean verification; Appendix~\ref{app:protocol} gives the full acceptance policy and the sampling and verification settings. Pass@32 is the percentage of problems with at least one accepted final candidate among 32 responses. Tok.\ is the mean number of generated tokens over all responses, including predicted feedback, abandoned attempts, and informal reasoning where present, but excluding prompt tokens. Table~\ref{tab:results} reports means and standard deviations, computed over three independent evaluations for each of our provers.

\begin{table}[t]
\caption{\textbf{Verified success and response length.} Pass: pass@32 (\%, Section~\ref{sec:acceptance}). Tok.: mean generated tokens per response. IDs follow Table~\ref{tab:conditions}. \emph{Before GRPO}: after initial SFT, before self-distillation. \emph{After GRPO}: after stage 3 of Figure~\ref{fig:training}a. \emph{After informal reasoning}: after the stage of Figure~\ref{fig:training}b (Section~\ref{sec:reasoning}). Like our ``+ reasoning'' models, the public provers \citep{lin2025goedelv2,ren2025deepseekproverv2} write informal reasoning before the proof.}
\label{tab:results}
\centering\small
\setlength{\tabcolsep}{4pt}
\begin{tabularx}{\linewidth}{@{}Y*{4}{>{\centering\arraybackslash}p{2.05cm}}@{}}
\toprule
& \multicolumn{2}{c}{miniF2F} & \multicolumn{2}{c}{ProofNet} \\
\cmidrule(lr){2-3}\cmidrule(l){4-5}
Model & Pass $\uparrow$ & Tok. & Pass $\uparrow$ & Tok. \\
\midrule
\multicolumn{5}{@{}l}{\textit{Before GRPO}} \\
WM8 (world model) & $74.66 \pm 0.51$ & $6{,}281 \pm 82$ & $14.74 \pm 1.02$ & $7{,}359 \pm 243$ \\
WM8-NR (no repair supervision) & $73.70 \pm 0.51$ & $5{,}266 \pm 60$ & $13.12 \pm 0.41$ & $6{,}776 \pm 70$ \\
WM4 (world model, 4B) & $72.41 \pm 0.83$ & $6{,}067 \pm 9$ & $14.02 \pm 0.27$ & $6{,}034 \pm 35$ \\
S8 (standard) & $72.00 \pm 0.43$ & $1{,}995 \pm 37$ & $13.39 \pm 0.31$ & $1{,}420 \pm 36$ \\
\midrule
\multicolumn{5}{@{}l}{\textit{After GRPO}} \\
WM8 (world model) & $75.54 \pm 0.43$ & $6{,}911 \pm 58$ & $16.35 \pm 0.41$ & $8{,}692 \pm 13$ \\
WM8-NR (no repair supervision) & $73.91 \pm 0.43$ & $5{,}013 \pm 53$ & $16.17 \pm 0.54$ & $6{,}035 \pm 102$ \\
WM4 (world model, 4B) & $74.66 \pm 0.47$ & $5{,}847 \pm 43$ & $16.26 \pm 0.41$ & $5{,}776 \pm 33$ \\
S8 (standard) & $70.36 \pm 0.66$ & $1{,}080 \pm 9$ & $13.93 \pm 0.68$ & $923 \pm 35$ \\
S8 (standard) + SFT replay & $71.45 \pm 0.31$ & $1{,}310 \pm 10$ & $13.93 \pm 0.41$ & $962 \pm 31$ \\
\midrule
\multicolumn{5}{@{}l}{\textit{After informal reasoning}} \\
WM8 + reasoning & $77.12 \pm 0.72$ & $6{,}831 \pm 29$ & $16.26 \pm 0.68$ & $11{,}401 \pm 58$ \\
S8 + reasoning & $75.68 \pm 0.72$ & $2{,}735 \pm 161$ & $13.57 \pm 0.41$ & $2{,}754 \pm 55$ \\
\midrule
\multicolumn{5}{@{}l}{\textit{Public provers}} \\
Goedel-Prover-V2-8B & $81.69 \pm 0.35$\textsuperscript{*} & $6{,}883 \pm 39$\textsuperscript{*} & $16.35 \pm 0.55$\textsuperscript{*} & $17{,}540 \pm 50$\textsuperscript{*} \\
DeepSeek-Prover-V2-7B & $77.80 \pm 0.26$\textsuperscript{*} & $4{,}095 \pm 18$\textsuperscript{*} & $22.55 \pm 0.13$\textsuperscript{*} & $5{,}111 \pm 20$\textsuperscript{*} \\
\bottomrule
\end{tabularx}
\par\smallskip
\begin{minipage}{\linewidth}
\footnotesize\raggedright
\textsuperscript{*} Checked with Lean v4.9.0. All other results use v4.15.0.
Appendix~\ref{app:lean-v490} also reports our provers with v4.9.0.
\end{minipage}
\end{table}

\subsection{Sharpening versus self-repair under GRPO}
\label{sec:results-grpo}

Before GRPO, WM8 leads S8 on both benchmarks (74.66\% vs.\ 72.00\% on miniF2F and 14.74\% vs.\ 13.39\% on ProofNet). WM4, half the size, also starts slightly ahead of S8 on both benchmarks. GRPO widens the gap between WM8 and S8.

\paragraph{The standard prover sharpens.} In a separate miniF2F pass@1 evaluation, S8 rises from 53.8\% to 62.4\% under GRPO. Its mean miniF2F response length falls from 1,995 to 1,080 tokens, and its mean pass@32 falls from 72.00\% to 70.36\%. With SFT replay during GRPO, S8 shows a milder version of the same miniF2F pattern, with mean response length falling to 1,310 tokens and mean pass@32 to 71.45\%. On ProofNet, both post-GRPO variants reach 13.93\% mean pass@32, up from 13.39\% (Table~\ref{tab:results}). The pattern on miniF2F is consistent with distribution sharpening toward proofs the model can already find \citep{yue2025does}, as observed for GRPO in Lean \citep{he2025rewarding} and for late-stage SFT and RL in Goedel-Prover-V2 \citep{lin2025goedelv2}.

\paragraph{World-model provers keep improving.} WM8's miniF2F pass@1 rises from 54.9\% to 65.2\% in the separate evaluation. Its mean pass@32 rises from 74.66\% to 75.54\% on miniF2F and from 14.74\% to 16.35\% on ProofNet, so its lead over S8 grows from 2.66 to 5.18 percentage points on miniF2F and from 1.35 to 2.42 on ProofNet. WM4 also improves its mean pass@32, from 72.41\% to 74.66\% on miniF2F and from 14.02\% to 16.26\% on ProofNet. In a separate ablation that, like S8, omits the feedback and replay losses, GRPO leaves WM8's miniF2F pass@32 nearly unchanged (74.66\% to 74.18\%), though still above S8's 70.36\%.
\paragraph{Self-repair contributes to success.} GRPO reinforces an entire response whose final candidate succeeds, including predicted errors and retries generated without intermediate Lean calls (Section~\ref{sec:objective}). In a separate pass@8 evaluation (Table~\ref{tab:feedback-main}), WM8's repair rate, the share of responses with at least two attempts, rises from 0.4\% to 18.3\% on miniF2F and from 0.3\% to 22.6\% on ProofNet. After GRPO, repair accounts for 4.3\% of WM8's solved miniF2F problems and 7.7\% of its solved ProofNet problems, up from zero on both benchmarks. A problem counts as solved only through repair when a later attempt succeeds and the first attempt of every sample has a known invalid verdict. WM8's mean response length grows from 6,281 to 6,911 tokens on miniF2F and from 7,359 to 8,692 on ProofNet. WM4, WM8-NR, and S8 generate shorter responses after GRPO on both benchmarks (Table~\ref{tab:results}). Goedel-Prover-V2 reports a related pattern for self-correction: pass@$N$ without correction stabilizes during RL, while pass@$N$ with verifier-guided self-correction keeps improving \citep{lin2025goedelv2}. Its correction rounds receive Lean's error messages, whereas WM8 repairs from its own predictions of them. WM8-NR keeps feedback prediction and both auxiliary losses but excludes repair examples (Section~\ref{sec:model-comparisons}), so before GRPO it sees no error-prediction target and never repairs (Table~\ref{tab:repair-stats}). In the post-GRPO pass@8 evaluation, it repairs in 7.9\% of responses on miniF2F and 5.4\% on ProofNet. Repair accounts for 0.9\% and 2.3\% of its solved problems, respectively. Its mean pass@32 changes from 73.70\% to 73.91\% on miniF2F and from 13.12\% to 16.17\% on ProofNet.

\subsection{Adding informal reasoning}
\label{sec:results-reasoning}

The third block of Table~\ref{tab:results} reports results after adding informal reasoning distilled from a teacher model to the post-GRPO checkpoints of WM8 and S8 (Section~\ref{sec:reasoning}). Even without informal reasoning, WM8 nearly matches S8 + reasoning on miniF2F (75.54\% vs.\ 75.68\% mean pass@32) and leads it on ProofNet (16.35\% vs.\ 13.57\%). With informal reasoning, WM8 reaches 77.12\% on miniF2F, our best result, and 16.26\% on ProofNet, leading S8 + reasoning on both benchmarks. Informal reasoning barely changes WM8's mean miniF2F response length (6,911 to 6,831 tokens) but more than doubles S8's (1,080 to 2,735).

\subsection{Comparison with public provers}
\label{sec:public-provers}

The last block of Table~\ref{tab:results} lists two public provers of similar size, Goedel-Prover-V2-8B and DeepSeek-Prover-V2-7B \citep{lin2025goedelv2,ren2025deepseekproverv2}. Both are trained to write informal reasoning before the proof, and Goedel-Prover-V2-8B also builds on a Qwen3 model \citep{yang2025qwen3}, although its initialization and training data differ from ours. We evaluate both on the same benchmarks and splits as our provers, following each prover's own generation pipeline and verifying its proofs with Lean v4.9.0. Our provers are trained and evaluated with Lean v4.15.0, and Appendix~\ref{app:lean-v490} also reports their results with v4.9.0.

WM8 + reasoning scores 77.12\% on miniF2F, 0.68 percentage points behind DeepSeek-Prover-V2-7B and 4.57 points behind Goedel-Prover-V2-8B. On ProofNet, WM8 scores 16.26\% with informal reasoning and 16.35\% without, the same as Goedel-Prover-V2-8B and 6.20 points behind DeepSeek-Prover-V2-7B. Variants of ProofNet validation problems appear in DeepSeek-Prover-V2's supervised fine-tuning data \citep{ren2025deepseekproverv2}. Goedel-Prover-V2-8B is a particularly challenging baseline, as its training also uses scaffolded data synthesis and model averaging \citep{lin2025goedelv2}, techniques that could be combined with Lean-level reasoning but are beyond the scope of this work.

We note that the public provers learn informal reasoning largely from larger models: Goedel-Prover-V2 trains on proofs with reasoning traces generated at scale with DeepSeek-Prover-V2-7B and DeepSeek-Prover-V2-671B \citep{lin2025goedelv2,lin2025goedelv2report}, and its released SFT corpus (Table~\ref{tab:data-sources}) holds 1,745,010 examples, about 15.6 times the size of our reasoning dataset; DeepSeek-Prover-V2-7B is fine-tuned on rollouts from the reinforcement-learning phase of DeepSeek-Prover-V2-671B \citep{ren2025deepseekproverv2}. Neither paper reports a separate cost for this data, whereas WM8's feedback supervision costs one Lean execution per proof attempt (Section~\ref{sec:reasoning}). All of these provers, ours included, still learn from verified proofs, and ours start from proofs generated by DeepSeek-Prover-V2 and from the Goedel-Prover-V2 corpus (Section~\ref{sec:data-curriculum}); the difference lies in the supervision added to those proofs.

\subsection{Comparison at equal GPU runtime}
\label{sec:matched-gpu-runtime}

Because WM8 generates more tokens per response than S8 and WM8-NR, we test whether its advantage persists when those provers can draw more samples within the same GPU budget (Table~\ref{tab:matched-gpu-runtime}). All provers in this comparison use n-gram speculative decoding, which speeds up WM8 generation by $4.2\times$ on miniF2F and $5.2\times$ on ProofNet and makes its feedback tokens cheaper than its tactic tokens. Since the cost per token varies, we set the budget by measured GPU generation time (Appendix~\ref{app:gpu-runtime}). At this matched budget, WM8 still leads both S8 checkpoints and WM8-NR by 1.4 to 2.2 percentage points across the pooled benchmarks, with all three 95\% confidence intervals above zero.

\begin{table}[t]
\caption{\textbf{Matched GPU runtime.} Each prover receives the same mean GPU generation time per problem as post-GRPO WM8 with 32 samples per problem. WM8's lead is its pass rate minus the listed prover's pass rate across all 859 miniF2F and ProofNet problems. Brackets show paired bootstrap 95\% confidence intervals.}
\label{tab:matched-gpu-runtime}
\centering\small
\begin{tabularx}{\linewidth}{@{}Yccc@{}}
\toprule
 & \multicolumn{2}{c}{Samples per problem} & \\
\cmidrule(lr){2-3}
Checkpoint & miniF2F & ProofNet & WM8 lead (percentage points) \\
\midrule
S8, after GRPO & 193 & 133 & $+2.2$ [0.9, 3.6] \\
S8, before GRPO & 73 & 122 & $+1.4$ [0.1, 2.8] \\
WM8-NR, after GRPO & 41 & 41 & $+1.5$ [0.3, 2.7] \\
\bottomrule
\end{tabularx}
\end{table}

\subsection{Accuracy of predicted feedback}
\label{sec:feedback-accuracy}

\begin{table}[t]
\caption{\textbf{Predicted feedback and repair.} Val.\ and Inv.: mean per-program block F1 on programs that the annotator labels valid and invalid (Appendix~\ref{app:feedback-quality}). Rec.: per-attempt error recall (\%). Rep.\ and Only come from a separate evaluation run with eight samples per problem. Rep.: share of responses with at least two attempts, including unfinished ones (\%). Only: share of the problems solved in that run that are solved only through repair (\%). Appendix~\ref{app:repair-stats} gives all metrics.}
\label{tab:feedback-main}
\centering\small
\setlength{\tabcolsep}{3.5pt}
\begin{tabular}{@{}l*{10}{r}@{}}
\toprule
& \multicolumn{5}{c}{miniF2F} & \multicolumn{5}{c}{ProofNet} \\
\cmidrule(lr){2-6}\cmidrule(l){7-11}
Checkpoint & Val. & Inv. & Rec. & Rep. & Only & Val. & Inv. & Rec. & Rep. & Only \\
\midrule
WM8, before GRPO & 0.98 & 0.54 & 3.3 & 0.4 & 0.0 & 0.94 & 0.26 & 0.6 & 0.3 & 0.0 \\
WM8, after GRPO & 0.97 & 0.72 & 70.6 & 18.3 & 4.3 & 0.95 & 0.29 & 58.7 & 22.6 & 7.7 \\
WM4, after GRPO & 0.97 & 0.72 & 70.7 & 17.4 & 3.5 & 0.97 & 0.49 & 64.9 & 27.9 & 9.3 \\
WM8-NR, after GRPO & 0.98 & 0.68 & 53.1 & 7.9 & 0.9 & 0.98 & 0.29 & 39.2 & 5.4 & 2.3 \\
\bottomrule
\end{tabular}
\end{table}

We compare the feedback blocks predicted by WM8 before and after GRPO and by WM4 and WM8-NR after GRPO with Lean's annotation of the same code, using block F1, which counts exact matches of whitespace-normalized blocks, and token F1, which gives partial credit for wording (Table~\ref{tab:feedback-main}; Appendices~\ref{app:feedback-quality} and~\ref{app:repair-stats}). Already before GRPO, proof states are predicted almost exactly: on valid programs, block F1 is at least 0.94 and token F1 at least 0.98 in every evaluated checkpoint and on both benchmarks. Invalid programs are harder, because the model must foresee where the proof fails and reproduce Lean's message; there, WM8's block F1 rises under GRPO from 0.54 to 0.72 on miniF2F and from 0.26 to 0.29 on ProofNet.

\paragraph{GRPO teaches the model to flag failing attempts.} WM8's per-attempt error recall rises from 3.3\% to 70.6\% on miniF2F and from 0.6\% to 58.7\% on ProofNet, at 98.5\% and 100\% precision after GRPO (Table~\ref{tab:error-presence}); this is the ability self-repair builds on (Section~\ref{sec:results-grpo}). SFT supplies error targets only through repair examples, whereas during GRPO the auxiliary feedback loss adds targets from the model's own failed candidates (Section~\ref{sec:objective}; Appendix~\ref{app:grpo-feedback-loss}). A flag does not imply that the predicted diagnosis or its position is correct, and many failures, especially on ProofNet, still go undetected.

\section{Conclusion}

Our Lean world-model prover predicts Lean's states and errors alongside its tactics and can retry within a response without calling Lean. On miniF2F, S8's pass@1 rises after GRPO and its mean pass@32 falls. WM8 improves on both metrics, reaching 75.54\% mean pass@32 on miniF2F and 16.35\% on ProofNet against 70.36\% and 13.93\% for S8. The 4B world-model prover also surpasses S8 on both benchmarks. Without the feedback and replay losses, GRPO barely changes WM8's miniF2F pass@32 (74.66\% to 74.18\%). Predicted states are nearly exact on valid proofs, and GRPO teaches WM8 to flag most failing attempts. In a separate pass@8 evaluation after GRPO, 4.3\% of WM8's solved miniF2F problems and 7.7\% of its solved ProofNet problems are solved only through repair. Without informal reasoning, WM8 nearly matches S8 + reasoning on miniF2F and leads it on ProofNet. With informal reasoning, WM8 reaches 77.12\% on miniF2F. Together, these results show that a prover can learn explicit Lean-level reasoning and self-repair from feedback supervision that requires one Lean execution per proof attempt and no teacher-model inference.

\section*{Reproducibility statement}
Section~\ref{sec:method} specifies the sequence format and learning objectives. Sections~\ref{sec:design} and~\ref{sec:evaluation} define the provers and metrics; Appendix~\ref{app:protocol} specifies the acceptance policy, sampling settings, and verification budgets. Appendices~\ref{app:data}, \ref{app:training-config}, and~\ref{app:annotation} document the data sources, dataset sizes, target construction, the training settings of every stage, and the informal annotation prompts. Appendix~\ref{app:grpo-analysis} analyzes GRPO training, Appendix~\ref{app:evaluation} lists the benchmark versions and defines and reports the feedback and repair metrics, and Appendix~\ref{app:examples} gives example prompts and targets for every training format. The annotated corpora and the main model checkpoints are available on Hugging Face,\footnote{\href{https://huggingface.co/collections/EPFL-LARA/formal-theorem-proving-with-lean-world-models}{\nolinkurl{https://huggingface.co/collections/EPFL-LARA/}\\\nolinkurl{formal-theorem-proving-with-lean-world-models}}} and the annotation and training code is available in the project repository on GitHub.\footnote{\url{https://github.com/epfl-lara/lean-world-model}}

\section*{AI use statement}
Generative AI assistants Claude and Codex help draft and revise the text, find and summarize literature, suggest analyses and evaluation controls, write parts of the training and evaluation code, and check reported numbers against logs and code. Kimi-K2.7-Code generates the informal reasoning annotations used for training (Appendix~\ref{app:annotation}), and the SFT collection includes Lean-verified proofs generated by DeepSeek-Prover-V2 and by our own provers (Section~\ref{sec:data-curriculum}). We have reviewed all AI-assisted work and take full responsibility for the paper's content: the authors checked AI-edited claims and numbers against the experiment logs, the code, and the cited papers; AI-written code was tested before use; and every proof counted as solved is verified by Lean.

\subsubsection*{Acknowledgments}
This research is supported in part by the Swiss National Science Foundation (grant number 10.006.623), the AI For Math Fund (administered by Renaissance Philanthropy and funded by XTX Markets), Apple, and the EPFL School of Computer and Communication Sciences. Etienne Bamas, Vladyslav Shashkov, and Emmanuel Abbe are also affiliated with Apple. The authors declare no other competing interests.

\bibliography{iclr2027_conference}
\bibliographystyle{iclr2027_conference}

\clearpage
\appendix
\raggedbottom
\makeatletter\setlength{\@fptop}{0pt}\setlength{\@fpsep}{12pt plus 2pt}\setlength{\@fpbot}{0pt plus 1fil}\makeatother
\section{Data construction}
\label{app:data}

\subsection{Supervised sources}

Table~\ref{tab:data-sources} lists the public sources and their roles in the shared SFT collection. Section~\ref{sec:data-curriculum} describes how iterative proof generation expands this collection and supplies failed attempts for repair histories.

\begin{table}[!htbp]
\caption{Public sources and their roles in the shared SFT proof collection.}
\label{tab:data-sources}
\centering\small
\begin{tabularx}{\linewidth}{@{}lY@{}}
\toprule
Source & Role in the collection \\
\midrule
\href{https://huggingface.co/datasets/Goedel-LM/Goedel-Pset-v1}{\texttt{Goedel-LM/Goedel-Pset-v1}} & Formal statements for initial and iterative proof generation. \\
\href{https://huggingface.co/datasets/Goedel-LM/SFT_dataset_v2}{\texttt{Goedel-LM/SFT\_dataset\_v2}} & Supplied proofs and repair histories, without their informal reasoning. \\
\href{https://huggingface.co/datasets/AI-MO/NuminaMath-LEAN}{\texttt{AI-MO/NuminaMath-LEAN}} & Supplied direct proofs. \\
\href{https://huggingface.co/datasets/uw-math-ai/APRIL}{\texttt{uw-math-ai/APRIL}} & Direct proofs and failed/corrected proof pairs. \\
\bottomrule
\end{tabularx}
\end{table}

\subsection{Feedback and repair targets}
\label{app:repair-targets}

We write SFT examples in the notation of Section~\ref{sec:method}. Let $x$ be the base prompt, with the instruction, the theorem statement, and its Lean context (the instruction differs between the two provers; Appendix~\ref{app:sft-examples}), $a_1,\ldots,a_T$ the tactic blocks of a verified proof, and $f_0,\ldots,f_T$ the compact feedback blocks that Lean returns for them (Section~\ref{sec:feedback-format}), where $f_0$ is the initial state and the optional $[f_T]$ holds diagnostics for the last block. In a repair history, the latest failed attempt has blocks $a'_1,\ldots,a'_k$ up to its first failing line, feedback $f'_0,\ldots,f'_{k-1}$, and the error block $f'_k$ for that line. With $\Rightarrow$ separating prompt and target, and omitting code fences and surrounding text, the main prompt--target formats are
\begin{align*}
\text{world model, direct:}\quad & x \;\Rightarrow\; f_0, a_1, f_1, \ldots, a_T, [f_T],\\
\text{world model, repair:}\quad & x, \underbrace{f'_0, a'_1, \ldots, f'_{k-1}, a'_k}_{\makebox[0pt]{\scriptsize failed prefix (input)}} \;\Rightarrow\; \underbrace{f'_k}_{\makebox[0pt]{\scriptsize error block (target)}},\; f_0, a_1, f_1, \ldots, a_T, [f_T],\\
\text{standard, direct:}\quad & x \;\Rightarrow\; a_1, \ldots, a_T,\\
\text{standard, repair:}\quad & x, \underbrace{f'_0, a'_1, \ldots, a'_k, f'_k}_{\makebox[0pt]{\scriptsize failed prefix and error block (input)}} \;\Rightarrow\; a_1, \ldots, a_T.
\end{align*}
The world-model repair prompt stops at the failing line, so the target begins with the error block, which the model learns to write before the corrected proof. The standard repair prompt keeps Lean's annotation of the failed attempt, including the error block, so the standard prover receives Lean's diagnosis, and its target is the bare corrected proof. In training, all these blocks are Lean's; when the world-model prover repairs at inference, its failed prefix carries its own predicted blocks $\hat f$ (Section~\ref{sec:repair}), whereas the standard prover sees Lean's blocks only in training, since our provers never call Lean during generation. When a history contains several failed attempts, the earlier ones precede the latest in the prompt, each with its annotation and error block. The world-model collection also keeps some direct proofs without annotations, so that the prover sees both formats. Appendix~\ref{app:sft-examples} gives the prompt and target templates with complete examples, and Appendix~\ref{app:repair-examples} shows repair examples.

\begin{table}[!htbp]
\caption{Token counts in three target formats for the same 5,000 randomly sampled proofs, measured with the Qwen3-8B tokenizer. Counts cover the whole target, proof and feedback. P50 and P95 denote the median and 95th percentile. Full-state feedback repeats the complete displayed state at each state annotation, whereas compact feedback lists only new or changed hypotheses.}
\label{tab:feedback-tokens}
\centering\small
\begin{tabularx}{\linewidth}{@{}Yrrr@{}}
\toprule
Target format & Mean tokens & P50 tokens & P95 tokens \\
\midrule
Clean proof only & 657 & 444 & 1,893 \\
Proof with compact feedback & 2,140 & 1,103 & 7,070 \\
Proof with full-state feedback & 4,793 & 1,475 & 19,327 \\
\bottomrule
\end{tabularx}
\end{table}

\subsection{Model-specific self-distillation and RL selection}
\label{app:rl-selection}

We use 94,701 problems from \href{https://huggingface.co/datasets/Goedel-LM/RL_dataset_V2}{the Goedel-Prover-V2 RL problem set} \citep{lin2025goedelv2}, reserving a random subset of 29,480 for self-distillation and a separate pool of 65,221 for GRPO selection (Table~\ref{tab:data-sizes}).

For self-distillation, each prover's initial SFT checkpoint samples 16 responses per problem. Lean-verified solutions are retained as supervised targets, so one problem may contribute multiple targets. Responses of the world-model provers whose final attempt succeeds after an earlier failure are retained as repair examples, except for WM8-NR, which excludes them. For world-model targets, predicted feedback is replaced with annotations returned by Lean; standard targets have inline feedback removed. Each model then trains on its retained targets by SFT at a learning rate of $2\times10^{-6}$. We add this short step to make GRPO training more stable, and in our measurements it does not change benchmark performance. The \emph{Before GRPO} rows of Table~\ref{tab:results} are measured before it, right after initial SFT.

Each self-distilled checkpoint generates eight responses per problem in the shared GRPO candidate pool. For each model independently, let $\hat p_{\mathrm{pre}}(x)$ be the number of responses accepted by Lean within the verification budget divided by eight. We retain problems satisfying
\begin{equation}
 0<\hat p_{\mathrm{pre}}(x)\leq 0.75.
 \label{eq:filter}
\end{equation}
Equation~\ref{eq:filter} selects problems with some verified successes but room for improvement. It follows the $(0,0.75]$ range used by Goedel-Prover-V2 and the moderate-success-rate selection of DeepSeek-Prover-V1.5 \citep{lin2025goedelv2,xin2024deepseekprover15}. Groups with equal rewards have zero group-relative advantages; unsuccessful responses can nevertheless receive different penalties under Equation~\ref{eq:reward}. Appendix~\ref{app:training-config} specifies the continued-pretraining, supervised-training, sampling, and GRPO settings.

\begin{table}[!htbp]
\caption{Dataset sizes. GRPO candidates are counted before model-specific filtering.}
\label{tab:data-sizes}
\centering\small
\begin{tabularx}{\linewidth}{@{}Yr@{}}
\toprule
Data & Count \\
\midrule
Initial SFT training examples & 2,763,895 \\
\quad Of which repair examples & 879,381 \\
\midrule
Self-distillation input problems & 29,480 \\
GRPO candidate problems & 65,221 \\
\bottomrule
\end{tabularx}
\end{table}

\FloatBarrier
\section{Training configuration}
\label{app:training-config}

WM8, WM8-NR, and S8 use Qwen3-8B-Base; WM4 uses Qwen3-4B-Base. Before supervised fine-tuning, the base models undergo continued pretraining (CPT) on Lean source and documentation. The subsequent stages are SFT, consisting of initial SFT and verified self-distillation, and GRPO (stages 2 and 3 of Figure~\ref{fig:training}a). Selected post-GRPO checkpoints additionally receive informal-reasoning SFT followed by a further GRPO stage. Tables~\ref{tab:training-cpt}--\ref{tab:training-grpo} list the settings of every stage.

Each prover uses its own self-distillation targets and filtered GRPO problem pool. WM8-NR excludes repair examples from initial SFT, self-distillation SFT, and supervised replay. The standard prover S8 uses neither the auxiliary feedback loss nor supervised replay; a control run that adds supervised replay to S8's GRPO changes its pass@32 little (Section~\ref{sec:results-grpo}).

\begin{table}[H]
\caption{Continued pretraining.}
\label{tab:training-cpt}
\centering\small
\begin{tabularx}{\linewidth}{@{}l p{3.3cm} Y@{}}
\toprule
Stage & Setting & Value \\
\midrule
CPT & Corpus & Lean source and documentation from Mathlib and Lean Pool (\href{https://github.com/Vilin97/lean-pool}{\texttt{Vilin97/lean-pool}}); 469,585 documents, 408\,MB of text, approximately 130M tokens \\
CPT & Objective & Next-token prediction; full fine-tuning \\
CPT & Context and packing & 32,768 tokens; packing enabled \\
CPT & Learning rate and duration & $5\times10^{-6}$; one epoch \\
CPT & Optimizer & AdamW \\
CPT & Schedule and warmup & Cosine decay; warmup over 3\% of training steps \\
CPT & Batch and accumulation & One packed sequence per device; one accumulation step \\
CPT & Precision & BF16; TF32 enabled \\
CPT & Gradient clipping & Maximum gradient norm 1.0 \\
CPT & Implementation & LLaMA-Factory; DeepSpeed ZeRO-2; FlashAttention-2; gradient checkpointing \\
\bottomrule
\end{tabularx}
\end{table}

\begin{table}[H]
\caption{Supervised stages, the sampling used for self-distillation, and the pre-RL problem filter. Common SFT settings apply to initial, self-distillation, and informal-reasoning SFT.}
\label{tab:training-sft}
\centering\small
\begin{tabularx}{\linewidth}{@{}l p{3.3cm} Y@{}}
\toprule
Stage & Setting & Value \\
\midrule
All SFT & Implementation & LLaMA-Factory; full fine-tuning; DeepSpeed ZeRO-2; FlashAttention-2 \\
All SFT & Context & 32,768 tokens \\
All SFT & Packing & Packed sequences with per-sequence attention masks \\
All SFT & Formatting and loss & No chat template; prompt tokens excluded from the loss \\
All SFT & Optimizer and schedule & Fused AdamW; cosine decay \\
All SFT & Batch and accumulation & One packed sequence per device; one accumulation step \\
All SFT & Precision & BF16; TF32 enabled \\
All SFT & Gradient clipping & Maximum gradient norm 1.0 \\
All SFT & Random seeds & Training seed 42; data seed 42 \\
\midrule
Initial SFT & Starting checkpoint & Corresponding CPT checkpoint \\
Initial SFT & Learning rate and duration & $10^{-5}$; one epoch \\
Initial SFT & Warmup & 5\% of training steps \\
\midrule
Self-distillation & Starting checkpoint & Each prover's initial SFT checkpoint \\
Self-distillation & Generation & 16 responses per problem; temperature 0.5; top-$p$ 0.95 \\
Self-distillation & Target selection & Retain verified solutions; WM8-NR excludes repair examples \\
Self-distillation & Feedback targets & Replace predicted feedback with Lean annotations for world-model targets \\
Self-distillation & SFT learning rate and duration & $2\times10^{-6}$; one epoch \\
Self-distillation & SFT warmup and weight decay & 3\% of training steps; weight decay 0 \\
\midrule
Pre-RL filter & Sampling and selection & Eight responses per problem and model; retain $0<\hat p_{\mathrm{pre}}\leq0.75$ \\
\midrule
Informal reasoning & Starting checkpoint & Selected post-GRPO checkpoint \\
Informal reasoning & SFT learning rate and duration & $10^{-5}$; two epochs \\
Informal reasoning & SFT warmup & 5\% of training steps \\
\bottomrule
\end{tabularx}
\end{table}

\begin{table}[H]
\caption{Auxiliary supervision during world-model GRPO. The standard prover S8 uses neither loss; Section~\ref{sec:results-grpo} reports a control run of S8 with supervised replay.}
\label{tab:training-aux}
\centering\small
\begin{tabularx}{\linewidth}{@{}l p{3.3cm} Y@{}}
\toprule
Component & Setting & Value \\
\midrule
Feedback loss & Coefficient & $\alpha=0.1$ \\
Feedback loss & Token weights & 0.3 for non-error feedback; 0.5 for feedback blocks containing an error \\
Feedback loss & Reduction & Weighted token cross-entropy normalized by the sum of token weights, as in Section~\ref{sec:objective} \\
Feedback loss & Eligible code & Successful and failed candidates; failed annotations stop at the first error \\
Feedback loss & Payload budgets & 4,000 characters per feedback-block body and a nominal 16,000-character aggregate budget, with oversized feedback elided \\
\midrule
Replay & Coefficient & $\rho=0.1$ \\
Replay & Sampling & 128 global replay examples per optimizer step \\
Replay & Pool & 161,030 direct and repair examples drawn at random from the SFT collection; WM8-NR excludes repair examples \\
Replay & Loss & Cross-entropy on target tokens only \\
Replay & Length filter & Prompt plus target at most 32,768 tokens \\
Replay & Microbatch and seed & Microbatch size 1; sampling seed 1234 \\
\bottomrule
\end{tabularx}
\end{table}

\begin{table}[H]
\caption{Shared GRPO settings. The informal-reasoning continuation uses the same settings except for its training duration. Validation settings refer to monitoring during training, not to the final benchmark protocol.}
\label{tab:training-grpo}
\centering\small
\begin{tabularx}{\linewidth}{@{}l p{3.3cm} Y@{}}
\toprule
Stage & Setting & Value \\
\midrule
GRPO & Implementation & Customized verl; vLLM rollouts \\
GRPO & Starting checkpoint & Self-distillation SFT checkpoint; informal-reasoning SFT checkpoint for the later continuation \\
GRPO & Rollout batch & 128 prompts, eight responses per prompt: 1,024 responses \\
GRPO & Initial duration & Two epochs \\
GRPO & Reasoning continuation & One additional epoch \\
GRPO & Learning rate and warmup & $3\times10^{-6}$; 25 warmup steps \\
GRPO & Prompt and response limits & 2,048 prompt tokens; 30,720 response tokens; 32,768 tokens total \\
GRPO & Training sampling & Temperature 1.0; top-$p$ 0.95 \\
GRPO & KL regularization & Coefficient $\beta=0.1$; low-variance KL estimator; separate loss, not part of the scalar reward \\
GRPO & Entropy coefficient & 0 \\
GRPO & Loss aggregation & Sequence mean of token means \\
GRPO & PPO minibatch & 128 prompts before expansion into rollouts \\
GRPO & Actor batching & One response per microbatch on each GPU; dynamic batching off \\
GRPO & Advantage normalization & Standard-deviation floor $(1-10^{-6})/\sqrt{8}$ \\
GRPO & Data seed & 1234 \\
GRPO & Verification & Lean v4.15.0; 60\,s candidate-execution timeout; 800,000 heartbeats \\
GRPO & Success reward & 1 for a verified proof; 0 for an ordinary proof failure \\
GRPO & Reward penalties & Construction: 0.2; candidate timeout: 0.02; nontermination: 0 \\
GRPO & Construction violations & Missing or altered declaration; changed context; an admission, unauthorized axiom, or other escape hatch; an unusable code block; an exact repeated candidate; penalized only in unsuccessful responses \\
GRPO & Validation frequency & Every 25 training steps \\
GRPO & Validation sampling & Held-out validation split of the RL problem set; temperature 0.3; top-$p$ 0.95; one response per problem; at most 500 problems \\
\bottomrule
\end{tabularx}
\end{table}

\section{Informal reasoning annotations}
\label{app:annotation}
This appendix documents the informal-reasoning data of Section~\ref{sec:reasoning} (Figure~\ref{fig:training}b). Each annotated example receives one reasoning segment per attempt: a solution path with the first seven fields of Table~\ref{tab:annotation-fields} for a direct proof or for the first attempt of a repair history, and a repair segment with the last three fields for each later attempt. Appendix~\ref{app:reasoning-data} summarizes the annotated examples, and Appendix~\ref{app:annotation-prompts} gives the teacher prompts.

\begin{table}[!htbp]
\centering\small
\caption{Informal annotation fields and their intended roles.}
\label{tab:annotation-fields}
\begin{tabularx}{\linewidth}{@{}lY@{}}
\toprule
Field & Role \\
\midrule
Problem Restatement & Mathematical task. \\
Useful Observations & Facts motivating the approach. \\
Reasoning Path & Development of the mathematical argument. \\
Key Derivation & Central equations or deductions. \\
Proof Type & Form of argument, including vacuity when applicable. \\
Formal Anchors & Connections between key steps and the supplied proof. \\
Final Solution & Compact, self-contained explanation. \\
\midrule
Error Analysis & Diagnosis of the preceding attempt's failure. \\
Revised Reasoning & Development of the next proposed argument. \\
Updated Proof Plan & Outline of the next attempt. \\
\bottomrule
\end{tabularx}
\end{table}

\subsection{Reasoning dataset}
\label{app:reasoning-data}

We annotate 111,880 training examples from the SFT collection (Section~\ref{sec:data-curriculum}): NuminaMath-LEAN proofs and a random sample of examples from the other sources, 83,177 direct proofs and 28,703 repair histories in total, each with one reasoning segment per attempt (Table~\ref{tab:reasoning-data}). Most repair histories (25,636) contain one failed attempt before the final proof; the remaining 3,067 contain two to five. Producing the annotations costs about US\$1,200.

\begin{table}[!htbp]
\caption{Annotated training examples by source.}
\label{tab:reasoning-data}
\centering\small
\begin{tabularx}{\linewidth}{@{}Yrrr@{}}
\toprule
Source & Direct & Repair & Total \\
\midrule
Goedel-Pset-v1 & 29,140 & 9,921 & 39,061 \\
NuminaMath-LEAN & 33,120 & 0 & 33,120 \\
Goedel-Prover-V2 SFT corpus & 14,517 & 10,190 & 24,707 \\
APRIL & 6,400 & 8,592 & 14,992 \\
\midrule
Total & 83,177 & 28,703 & 111,880 \\
\bottomrule
\end{tabularx}
\end{table}

\subsection{Annotation prompts}
\label{app:annotation-prompts}

Kimi-K2.7-Code with high reasoning effort generates every annotation; Appendix~\ref{app:annotation-examples} shows generated examples. The token ranges in the prompts are budgets, not measured output lengths. For a direct proof, the model receives the verified proof on standard input together with the prompt below and writes the seven-section solution path.

\noindent{\small\textbf{Direct-proof prompt}}\par\vspace{1pt}
\begin{lstlisting}[style=prose]
Produce training-data-friendly mathematical reasoning for the solved Lean proof in stdin.

Goal:
Write an informal solution path that reads like a human deriving the proof from the problem statement, not like a commentary on existing code.

Requirements:
- Write 700-5000 tokens, scaling length to the complexity of the proof.
- Prioritize mathematical reasoning, useful observations, and why the key moves are natural.
- Use the Lean proof only as a ground-truth source for the verified argument.
- Do not present the text as a line-by-line explanation of the Lean code.
- Do not over-emphasize tactics, temporary hypothesis names, or implementation details.
- Short Lean snippets are allowed only in the [Formal Anchors] section.
- Explain how one might discover the key substitutions or special cases.
- Do not invent a different proof or add unsupported claims.
- Do not include fake failed attempts, private chain-of-thought, or speculation.
- If the proof works because the hypotheses are inconsistent, clearly flag that as a vacuous proof.
- Avoid repeating the same derivation across sections.

Output format:

[Problem Restatement]
Restate the mathematical claim in plain language.

[Useful Observations]
List the observations that make the proof direction natural.

[Reasoning Path]
Give the main derivation as if solving the problem from scratch. Focus on why each special point, substitution, or transformation is chosen.

[Key Derivation]
Present the central equations cleanly and sequentially.

[Proof Type]
State whether this is a direct proof, contradiction proof, vacuous proof from inconsistent hypotheses, case split, etc.

[Formal Anchors]
Briefly connect the reasoning to the Lean proof using only a few key snippets or theorem steps.

[Final Solution]
Give a polished compact solution that could stand alone without Lean.
\end{lstlisting}

For a repair history, the first segment is produced with the same direct-proof prompt applied to the first attempt, extended by the hidden-context block below, which asks for the confident reasoning behind that attempt rather than a commentary on its failure.

\noindent{\small\textbf{Hidden context appended for the first segment of a repair history}}\par\vspace{1pt}
\begin{lstlisting}[style=prose]
Hidden context for this specific input, which you must never reveal, reference, or hint at in the output:
- The proof in stdin was written by a solver who fully believed it was correct and complete. Treat it as the complete correct solution and write the reasoning accordingly, in the solver's confident voice.
- If the code looks unfinished or ends abruptly, it was merely cut off during copying: silently infer the most natural intended completion of the argument and write the reasoning as if that full argument were given. Never mention that anything is missing or unfinished.
- Never question, verify, or comment on the correctness, completeness, or compilability of the proof or of the statement, even if you privately doubt a step; present the argument the attempt embodies as a confident derivation.
- Never address the reader with requests, apologies, or caveats.
- Fill every required section with confident mathematical content exactly as specified above; never leave a section empty or state that content is unavailable.
\end{lstlisting}

For each later segment, the model receives the problem statement, the previous attempt with its error block, the segment already written for it, and the new attempt, together with the prompt below. The sentence ``The new attempt is the final proof and it is verified correct.'' is used for the verified final attempt; for an intermediate attempt that also fails, it is replaced by the hidden-context block shown after the prompt.

\noindent{\small\textbf{Repair-segment prompt (new attempt is the final, verified proof)}}\par\vspace{1pt}
\begin{lstlisting}[style=prose]
Write the NEXT segment of a training-data-friendly reasoning trace for the Lean 4 proof repair given in stdin.

stdin contains:
1. the problem statement,
2. the previous proof attempt, annotated with the compiler error that ended it,
3. the reasoning segment already written for that previous attempt,
4. the new proof attempt.

The segment you write must read as the same person continuing the same train of thought: they just saw the compiler error, they diagnose it, and they derive the new attempt.

The new attempt is the final proof and it is verified correct.

Requirements:
- Write 300-2000 tokens, scaling with the complexity of the change.
- Open by reacting naturally to the compiler error (for example noticing that a lemma application was rejected) and explain concretely what was wrong in the previous reasoning.
- Paraphrase the error in mathematical terms; do not quote the raw feedback blocks at length.
- Then derive the new attempt as a confident, forward-looking continuation, not as a diff description of the code change.
- Discuss only the error that actually occurred; never foreshadow later failures.
- Stay consistent with the previous reasoning segment; refer back to it naturally where helpful.
- Do not write a line-by-line commentary on the code; short Lean snippets only where genuinely clarifying.
- Do not describe moves the new attempt does not actually make.

Output format:

[Error Analysis]
What went wrong in the previous attempt and why.

[Revised Reasoning]
The corrected derivation and why the new key moves are right.

[Updated Proof Plan]
A compact, confident summary of the plan the new attempt implements.
\end{lstlisting}

\noindent{\small\textbf{Hidden context used instead when the new attempt also fails}}\par\vspace{1pt}
\begin{lstlisting}[style=prose]
Hidden context you must never reveal: the new attempt will also fail to compile later. Write as someone who does not know that. The new attempt's code may be cut off at the point where the compiler stopped; if it looks incomplete, infer the most natural intended continuation of the plan and present it seamlessly.
\end{lstlisting}

\normalsize
\FloatBarrier
\section{GRPO training analysis}
\label{app:grpo-analysis}

\subsection{Auxiliary feedback loss}
\label{app:grpo-feedback-loss}

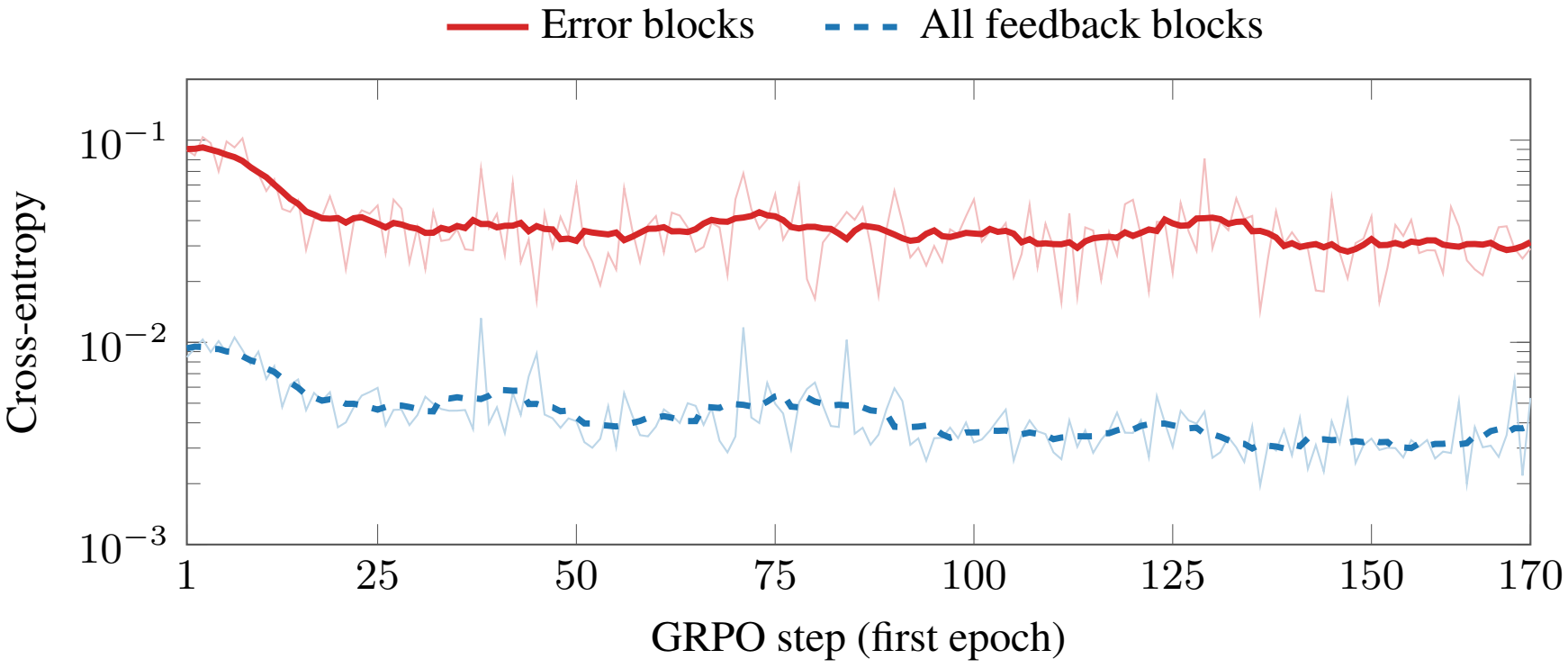
\begin{figure}[!htbp]
\centering
\begin{tikzpicture}
\begin{semilogyaxis}[
  width=0.82\linewidth, height=5.0cm,
  xmin=1, xmax=170, ymin=0.001, ymax=0.2,
  xtick={1,25,50,75,100,125,150,170},
  xlabel={GRPO step (first epoch)}, ylabel={Cross-entropy},
  label style={font=\small}, tick label style={font=\footnotesize},
  axis line style={figuremuted}, tick style={figuremuted},
  every axis label/.append style={text=figureink},
  legend cell align=left,
  legend columns=2,
  legend style={font=\footnotesize, draw=none, fill=none, at={(0.5,1.03)}, anchor=south,
    /tikz/every even column/.append style={column sep=1.2em}},
]
\addplot[repairred!30, line width=0.4pt, forget plot] table[col sep=comma, x=step, y=error] {figures/data/feedback_ce_epoch1.csv};
\addplot[repairred, line width=1.3pt] table[col sep=comma, x=step, y=errorsmooth] {figures/data/feedback_ce_epoch1.csv};
\addlegendentry{Error blocks}
\addplot[feedbackblue!30, line width=0.4pt, forget plot] table[col sep=comma, x=step, y=feedback] {figures/data/feedback_ce_epoch1.csv};
\addplot[feedbackblue, line width=1.3pt, dashed] table[col sep=comma, x=step, y=feedbacksmooth] {figures/data/feedback_ce_epoch1.csv};
\addlegendentry{All feedback blocks}
\end{semilogyaxis}
\end{tikzpicture}
\caption{\textbf{Auxiliary feedback loss during WM8's first GRPO epoch.} Teacher-forced cross-entropy on the Lean annotations of the model's own sampled candidates, over the tokens of all feedback blocks and of error blocks only (log scale). Thin lines show per-step values; thick lines show an 11-step centered moving average.}
\label{fig:feedback-ce}
\end{figure}

Figure~\ref{fig:feedback-ce} shows the auxiliary feedback loss (Section~\ref{sec:objective}) during the first of WM8's two GRPO epochs, 170 steps. Averaged over the first and the last ten steps of the epoch, the cross-entropy on error blocks falls from 0.088 to 0.029, and the cross-entropy over all feedback blocks, including proof-state blocks, falls from 0.0093 to 0.0037. The ratio of the error-block to the all-feedback cross-entropy is about 9.5 over the first ten steps and 7.9 over the last ten, in line with the gap between predicted states and predicted failures in Section~\ref{sec:feedback-accuracy}.

\subsection{Feedback masking}
\label{app:feedback-masking}

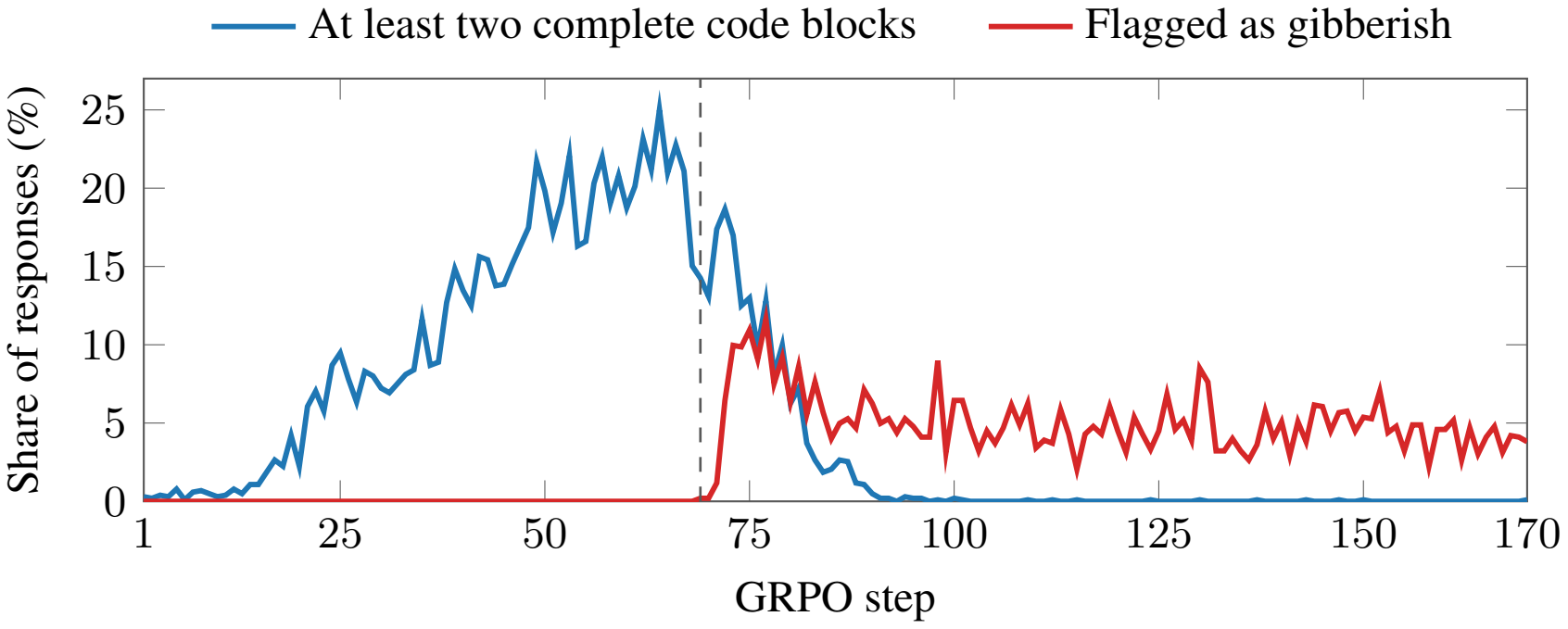
\begin{figure}[!htbp]
\centering
\begin{tikzpicture}
\begin{axis}[
  width=0.82\linewidth, height=4.6cm,
  xmin=1, xmax=170, ymin=0, ymax=27,
  xtick={1,25,50,75,100,125,150,170}, ytick={0,5,10,15,20,25},
  xlabel={GRPO step}, ylabel={Share of responses (\%)},
  label style={font=\small}, tick label style={font=\footnotesize},
  axis line style={figuremuted}, tick style={figuremuted},
  every axis label/.append style={text=figureink},
  legend cell align=left, legend columns=2,
  legend style={font=\footnotesize, draw=none, fill=none, at={(0.5,1.03)}, anchor=south,
    /tikz/every even column/.append style={column sep=1.2em}},
]
\addplot[feedbackblue, line width=1.1pt] table[col sep=comma, x=step, y=repair] {figures/data/masking_epoch1.csv};
\addlegendentry{At least two complete code blocks}
\addplot[repairred, line width=1.1pt] table[col sep=comma, x=step, y=gibberish] {figures/data/masking_epoch1.csv};
\addlegendentry{Flagged as gibberish}
\draw[figuremuted, dashed, line width=0.5pt] (axis cs:69,0) -- (axis cs:69,27);
\end{axis}
\end{tikzpicture}
\caption{\textbf{A GRPO run with predicted feedback masked from the policy-gradient loss.} Per step, the share of the 1,024 sampled responses that complete at least two code blocks (a stricter criterion than that used for the repair rate in Appendix~\ref{app:repair-stats}, which also counts unfinished attempts) and the share flagged by the gibberish heuristic of this subsection (at least 30 characters from the listed scripts in a response). The dashed line marks the first step with a flagged response (step 69).}
\label{fig:masking}
\end{figure}

Section~\ref{sec:objective} applies the GRPO loss and the KL penalty to the whole response, including predicted feedback. We also train a variant that masks predicted feedback from the policy-gradient loss, separating policy and feedback supervision, analogous to the action and observation losses in language-agent world-model co-training \citep{lu2026paw}; the KL penalty still covers these tokens.
Our runs with this masking become unstable, as in the run of Figure~\ref{fig:masking}. After about 70 steps, the model begins to write gibberish, and training degrades. We flag gibberish with a simple heuristic for scripts we do not expect in these Lean responses: a response is flagged if it contains, anywhere, at least 30 characters from CJK, Hangul, Kana, Cyrillic, Arabic, Hebrew, Devanagari, or Thai. Greek letters and mathematical symbols do not count, since Lean proofs use them. The heuristic can flag meaningful text and misses gibberish in Latin script. Around the same time, the model stops repairing: the share of responses that complete a second attempt, about 20\% over steps 60--67, falls to nearly zero by step 90 and does not recover. This is not a controlled ablation: besides masking, the run uses one GRPO epoch instead of two, additional reward penalties, a different replay pool, and an older version of our training code, and we have not identified the cause. Several masked runs collapse in this way. Gibberish also appears in some unmasked runs without supervised replay; we have not observed it in runs that combine unmasked training with both the auxiliary feedback loss and supervised replay, as our main world-model runs do (Section~\ref{sec:objective}).

\subsection{Verifier timeouts}
\label{app:grpo-timeouts}

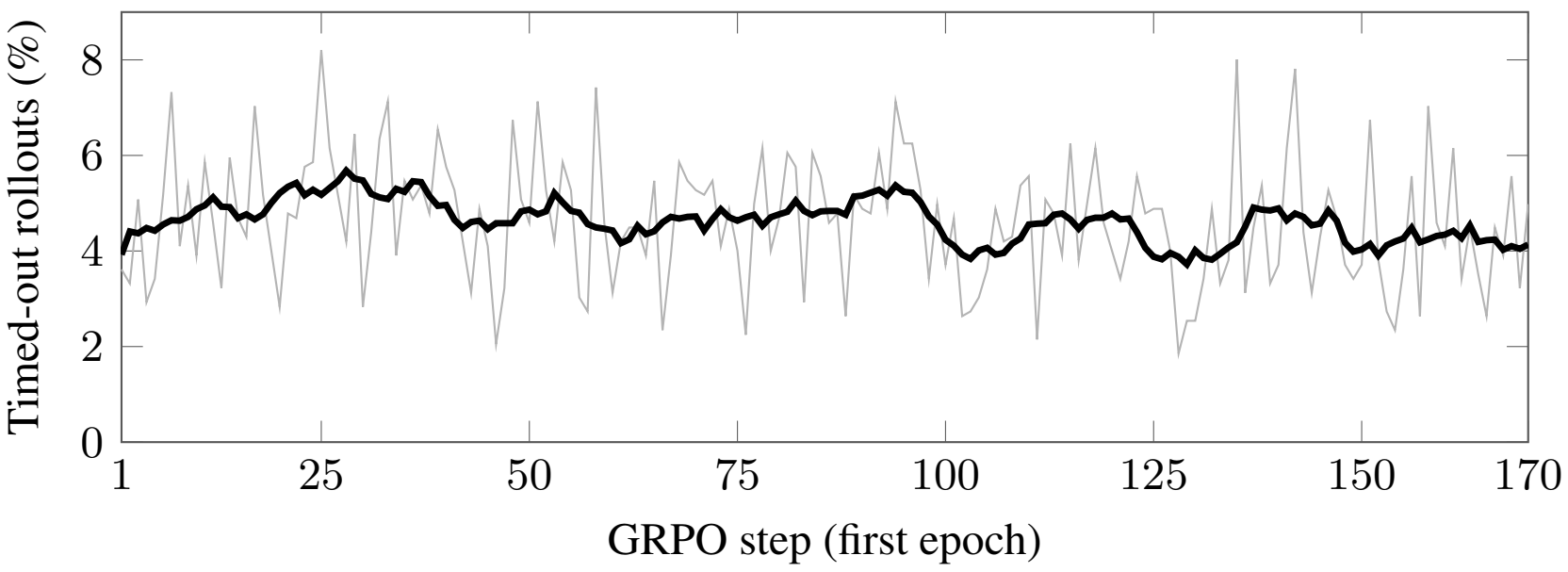
\begin{figure}[!htbp]
\centering
\begin{tikzpicture}
\begin{axis}[
  width=0.82\linewidth, height=4.6cm,
  xmin=1, xmax=170, ymin=0, ymax=9,
  xtick={1,25,50,75,100,125,150,170}, ytick={0,2,4,6,8},
  xlabel={GRPO step (first epoch)}, ylabel={Timed-out rollouts (\%)},
  label style={font=\small}, tick label style={font=\footnotesize},
  axis line style={figuremuted}, tick style={figuremuted},
  every axis label/.append style={text=figureink},
]
\addplot[figuremuted!45, line width=0.4pt] table[col sep=comma, x=step, y=timeout] {figures/data/timeout_epoch1.csv};
\addplot[figureink, line width=1.3pt] table[col sep=comma, x=step, y=timeoutsmooth] {figures/data/timeout_epoch1.csv};
\end{axis}
\end{tikzpicture}
\caption{\textbf{Verifier timeouts during WM8's first GRPO epoch.} Share of the 1,024 rollouts per step whose final candidate exceeds Lean's 60\,s limit. The thin line shows per-step values; the thick line shows an 11-step centered moving average.}
\label{fig:timeouts}
\end{figure}

During GRPO, Lean checks the final candidate of each sampled response with a time limit of 60\,s (Table~\ref{tab:training-grpo}). A candidate that exceeds it receives no verdict: its response stays in its GRPO group but earns no success reward, receives the small penalty $\lambda_{\mathrm{time}}=0.02$ of Equation~\ref{eq:reward}, and yields no target for the auxiliary feedback loss. By contrast, a response whose verification fails for infrastructure reasons, not because of its proof, is dropped from its group. In WM8's first GRPO epoch, 4.6\% of the 1,024 rollouts per step time out on average (Figure~\ref{fig:timeouts}). We keep the 60\,s limit because such candidates often contain tactics whose checking runs far longer, so a longer limit would slow training considerably for little expected benefit. The penalty is meant to discourage these costly tactics. Consistent with this aim, the timeout rate falls slightly, from 4.8\% over steps 1--25 to 4.3\% over steps 146--170, and to 3.5\% over steps 229--253 in the second epoch.

\FloatBarrier
\section{Evaluation details}
\label{app:evaluation}

\subsection{Benchmark versions}
\label{app:benchmarks}

Table~\ref{tab:benchmarks} lists the benchmark files we use. For miniF2F, we take the statements from the Goedel-Prover repository and apply the corrections released with Goedel-Prover-V2 \citep{lin2025goedel,lin2025goedelv2}. We evaluate both the validation and the test split of miniF2F and ProofNet.

\begin{table}[!htbp]
\caption{Benchmark versions.}
\label{tab:benchmarks}
\centering\small
\begin{tabularx}{\linewidth}{@{}lrY@{}}
\toprule
Benchmark & Problems & Source \\
\midrule
miniF2F & 488 & \href{https://github.com/Goedel-LM/Goedel-Prover/blob/main/datasets/minif2f.jsonl}{\texttt{Goedel-LM/Goedel-Prover}, \texttt{datasets/minif2f.jsonl}}, with corrections from \href{https://github.com/Goedel-LM/Goedel-Prover-V2/blob/main/dataset/minif2f.jsonl}{\texttt{Goedel-LM/Goedel-Prover-V2}, \texttt{dataset/minif2f.jsonl}} \\
ProofNet & 371 & \href{https://github.com/deepseek-ai/DeepSeek-Prover-V1.5/blob/main/datasets/proofnet.jsonl}{\texttt{deepseek-ai/DeepSeek-Prover-V1.5}, \texttt{datasets/proofnet.jsonl}} \\
\bottomrule
\end{tabularx}
\end{table}

\subsection{Acceptance policy, sampling, and verification}
\label{app:protocol}

\paragraph{Acceptance policy.} Predicted feedback blocks are Lean comments; they are removed before verification and play no role in the verdict (Section~\ref{sec:feedback-format}). A final candidate is accepted if it keeps the benchmark's imports, Lean compiles it without errors, and it contains a declaration whose elaborated signature, as Lean prints it, equals that of the original statement. Candidates that contain \texttt{sorry} or \texttt{admit} (placeholders that close a goal without a proof), or that declare axioms, opaque constants, or unsafe definitions, are rejected before compilation.

\paragraph{Sampling and verification.} For pass@32, each of our provers samples 32 responses per problem at temperature 0.7 and top-$p$ 0.95, with at most 32,768 generated tokens per response. The last complete Lean code block of a response is its final candidate (Section~\ref{sec:repair}); a response without one fails. Lean with Mathlib checks each final candidate from our provers with a time limit of 180\,s and a limit of 800,000 heartbeats (Lean's deterministic measure of computation). A candidate that exceeds either limit counts as unsolved. We use Lean v4.15.0 for all results of our provers in Table~\ref{tab:results}. Public provers are evaluated with the same sample count, following their own generation pipelines, and their proofs are checked with Lean v4.9.0 (Section~\ref{sec:public-provers}).

A response counts as one sample even when it contains several attempts: only its final candidate determines success, and earlier attempts never count as additional samples. For pass@1 on miniF2F, each of our provers samples one response per problem at temperature 0.3; for S8, we report the mean over five such evaluations.

\subsection{Results with Lean v4.9.0}
\label{app:lean-v490}
Our provers are trained and evaluated with Lean v4.15.0. The public provers report their own results with release candidates of Lean v4.9.0 \citep{lin2025goedelv2,ren2025deepseekproverv2}, and we check their proofs with Lean v4.9.0 (Section~\ref{sec:public-provers}). For each of our provers, we also sample new responses in three independent evaluations and check their final candidates with Lean v4.9.0. Table~\ref{tab:results-v490} compares the resulting pass@32 with the v4.15.0 results of Table~\ref{tab:results}. With v4.9.0, our provers before and after GRPO score 0.68 to 1.91 percentage points higher on miniF2F pass@32, while their ProofNet pass@32 changes by at most 0.45 points. For WM8 + reasoning and S8 + reasoning, pass@32 rises or falls by at most 1.30 points on either benchmark. WM8 leads S8 on both benchmarks before and after GRPO with either Lean version. With v4.9.0, WM8 + reasoning and S8 + reasoning have similar miniF2F pass@32 (76.84\% and 76.98\%), and WM8 + reasoning leads on ProofNet (16.89\% vs.\ 12.40\%).

\begin{table}[!htbp]
\caption{Mean and standard deviation of pass@32 (\%) with Lean v4.15.0, as in Table~\ref{tab:results}, and with Lean v4.9.0. Each of our provers is evaluated three times independently with each version. The public provers are evaluated only with v4.9.0.}
\label{tab:results-v490}
\centering\small
\setlength{\tabcolsep}{4pt}
\begin{tabularx}{\linewidth}{@{}Y*{4}{>{\centering\arraybackslash}p{2.05cm}}@{}}
\toprule
& \multicolumn{2}{c}{miniF2F} & \multicolumn{2}{c}{ProofNet} \\
\cmidrule(lr){2-3}\cmidrule(l){4-5}
Model & v4.15.0 & v4.9.0 & v4.15.0 & v4.9.0 \\
\midrule
\multicolumn{5}{@{}l}{\textit{Before GRPO}} \\
WM8 (world model) & $74.66 \pm 0.51$ & $75.95 \pm 0.26$ & $14.74 \pm 1.02$ & $14.82 \pm 0.38$ \\
WM8-NR (no repair supervision) & $73.70 \pm 0.51$ & $74.86 \pm 0.42$ & $13.12 \pm 0.41$ & $12.85 \pm 0.64$ \\
WM4 (world model, 4B) & $72.41 \pm 0.83$ & $74.25 \pm 0.39$ & $14.02 \pm 0.27$ & $13.66 \pm 0.55$ \\
S8 (standard) & $72.00 \pm 0.43$ & $73.91 \pm 0.51$ & $13.39 \pm 0.31$ & $13.57 \pm 0.25$ \\
\midrule
\multicolumn{5}{@{}l}{\textit{After GRPO}} \\
WM8 (world model) & $75.54 \pm 0.43$ & $76.91 \pm 0.31$ & $16.35 \pm 0.41$ & $16.35 \pm 0.41$ \\
WM8-NR (no repair supervision) & $73.91 \pm 0.43$ & $75.07 \pm 0.12$ & $16.17 \pm 0.54$ & $15.99 \pm 0.56$ \\
WM4 (world model, 4B) & $74.66 \pm 0.47$ & $76.23 \pm 0.71$ & $16.26 \pm 0.41$ & $15.90 \pm 0.54$ \\
S8 (standard) & $70.36 \pm 0.66$ & $71.93 \pm 0.21$ & $13.93 \pm 0.68$ & $14.10 \pm 0.62$ \\
S8 (standard) + SFT replay & $71.45 \pm 0.31$ & $72.13 \pm 0.29$ & $13.93 \pm 0.41$ & $13.48 \pm 0.44$ \\
\midrule
\multicolumn{5}{@{}l}{\textit{After informal reasoning}} \\
WM8 + reasoning & $77.12 \pm 0.72$ & $76.84 \pm 0.36$ & $16.26 \pm 0.68$ & $16.89 \pm 0.16$ \\
S8 + reasoning & $75.68 \pm 0.72$ & $76.98 \pm 0.12$ & $13.57 \pm 0.41$ & $12.40 \pm 0.71$ \\
\midrule
\multicolumn{5}{@{}l}{\textit{Public provers}} \\
Goedel-Prover-V2-8B & \NA & $81.69 \pm 0.35$ & \NA & $16.35 \pm 0.55$ \\
DeepSeek-Prover-V2-7B & \NA & $77.80 \pm 0.26$ & \NA & $22.55 \pm 0.13$ \\
\bottomrule
\end{tabularx}
\end{table}

\subsection{Feedback-accuracy metrics}
\label{app:feedback-quality}

Section~\ref{sec:feedback-accuracy} compares the feedback that the world-model provers predict, without informal reasoning, with the feedback Lean returns for the same programs. This subsection defines the metrics; Appendix~\ref{app:repair-stats} reports the results.

\paragraph{Programs and references.} We evaluate every feedback block in the responses that four world-model checkpoints generate for miniF2F and ProofNet problems: WM8 before and after GRPO, WM4 after GRPO, and WM8-NR after GRPO. For a program $i$, $\hat z_i$ is the code together with the feedback blocks the model predicts for it. To build the reference $z_i$, we remove these blocks, run Lean on the remaining code, and insert Lean's states and messages in the format of Section~\ref{sec:feedback-format}. As in training, annotation stops at the first error, so the reference of an invalid program contains no blocks after the error block of its first failing line. The annotator marks a program valid if Lean reports no error and no \texttt{sorry} for it, unresolved if the check times out or hits an infrastructure failure, and invalid otherwise. Unresolved programs are rare and are excluded from all metrics, since their reference cannot be measured.

\paragraph{Blocks, anchors, and tokens.} A feedback block is a complete comment that opens with \texttt{/- <feedback>} and closes with \texttt{</feedback> -/}; the tags match regardless of case and surrounding whitespace, and an unclosed block is not extracted. Its content is the text between the tags, with leading and trailing whitespace removed and every internal run of whitespace replaced by a single space, so that indentation and line wrapping do not affect matching; case, identifiers, and punctuation are kept. Let $B_i$ and $\hat B_i$ be the multisets of block contents in $z_i$ and $\hat z_i$, in which repeated blocks keep their multiplicity. The anchor of a block is the number of nonempty lines of code before it in its own program, counted after earlier feedback blocks have been removed, so that they do not shift later anchors; $A_i$ and $\hat A_i$ are the multisets of (anchor, content) pairs. Finally, $T_i$ and $\hat T_i$ pool the tokens of all block contents on each side, where the regular expression \verb!\w+|[^\w\s]! splits each block's content into maximal runs of Unicode word characters and single characters that are neither word characters nor whitespace.

\paragraph{Multiset F1.} For a reference multiset $G$ and a predicted multiset $P$, let $c_G(u)$ and $c_P(u)$ count the occurrences of an item $u$, and let $O(G,P)=\sum_u \min\{c_G(u),c_P(u)\}$ be the size of their overlap. The F1 score between them is
\[
F(G,P)=\begin{cases}1, & |G|+|P|=0,\\[2pt] \dfrac{2\,O(G,P)}{|G|+|P|}, & \text{otherwise,}\end{cases}
\]
so predicting no feedback where Lean returns none counts as agreement, and a program with feedback on only one side scores 0. The three per-program scores are
\[
\mathrm{BlockF1}_i=F(B_i,\hat B_i),\qquad \mathrm{AnchoredF1}_i=F(A_i,\hat A_i),\qquad \mathrm{TokenF1}_i=F(T_i,\hat T_i).
\]
Block F1 counts a predicted block only if its normalized content equals that of a reference block and ignores the order of the blocks; position-anchored F1 also requires the same anchor, so a block counts only if it has the right content and follows the same number of lines of code; token F1 gives partial credit when the predicted wording differs from Lean's and ignores block boundaries, order, and positions.

\paragraph{Error-presence detection.} Error presence is scored over all labeled attempts, using Lean's errors as ground truth: an attempt is a reference positive if Lean reports an error for it, and a predicted positive if its text contains an error entry (Section~\ref{sec:feedback-format}), that is, a match for \verb!--\s*type\s*:\s*error\b! regardless of case. Precision is the fraction of predicted positives that are reference positives, recall is the fraction of reference positives that are predicted positives, accuracy is the fraction of attempts classified correctly, and F1 is the harmonic mean of precision and recall. These metrics ignore the text and position of the predicted error.

\paragraph{Aggregation.} The three feedback F1 scores are averaged over programs, overall and separately for valid and invalid programs: for a set $S$ of programs and a per-program score $m_i$, we report $\bar m_S=\frac{1}{|S|}\sum_{i\in S} m_i$. Each program receives equal weight; counts are not pooled across programs. The error-presence metrics are computed over all labeled attempts.

\subsection{Feedback prediction and repair across provers}
\label{app:repair-stats}

This subsection compares four world-model checkpoints, WM8 before and after GRPO, WM4 after GRPO, and WM8-NR after GRPO; the repair statistics also include WM8-NR before GRPO. Table~\ref{tab:feedback-quality} reports the feedback accuracy defined in Appendix~\ref{app:feedback-quality}, Table~\ref{tab:error-presence} the per-attempt error presence, and Table~\ref{tab:repair-stats} how often responses repair. A response \emph{repairs} if it contains at least two attempts, counting an attempt whose code block is left incomplete, and \emph{attempts} is the mean number of attempts per response. A problem is \emph{solved only through repair} if a later attempt succeeds while every first attempt across all its samples has a known invalid verdict; we report these problems as a percentage of the problems solved. The repair statistics come from a separate evaluation run with eight samples per problem, and their shares of solved problems refer to the problems solved in that run. On ProofNet, for example, WM8 after GRPO solves 52 problems in that run, 4 of them only through repair (7.69\%).

\paragraph{States are learned in SFT.} On valid programs, block F1 is at least 0.94 and token F1 at least 0.98 in every checkpoint, and WM8's valid-program block F1 barely changes under GRPO (0.98 to 0.97 on miniF2F, 0.94 to 0.95 on ProofNet). Requiring the correct anchor lowers mean per-program F1 by at most 0.003 in every group.

\paragraph{Errors are learned in GRPO.} Before GRPO, WM8 flags almost none of the attempts that Lean rejects (recall 3.3\% on miniF2F and 0.6\% on ProofNet), and its invalid programs reach block F1 of only 0.54 and 0.26. After GRPO, recall rises to 70.6\% and 58.7\%, and invalid-program block F1 rises to 0.72 and 0.29. These gains do not extend to every feedback metric: WM8's overall token F1 on miniF2F falls from 0.82 to 0.79, and its overall ProofNet block F1 stays at 0.32. SFT offers few error targets: state blocks recur along every proof, whereas each repair target supplies a single error block and direct proofs supply none (Appendix~\ref{app:repair-targets}). GRPO adds error targets from the model's own failed candidates, annotated by Lean through the first error, and the teacher-forced cross-entropy on error blocks falls from 0.088 to 0.029 during WM8's first epoch (Appendix~\ref{app:grpo-feedback-loss}). One likely reason for the failures WM8 still misses is their diversity: a tactic may not prove its goal, a lemma may not apply, a name may be unavailable, or an expression may have the wrong type, and many such failures are rare in any given context.

\paragraph{Repair follows error prediction.} Before GRPO, WM8 repairs in 0.4\% and 0.3\% of its responses, and no problem is solved only through repair. After GRPO, it repairs in 18.3\% and 22.6\% of its responses, with 1.84 and 2.23 attempts per response on average, and 4.3\% and 7.7\% of the problems it solves are solved only through repair. WM4 behaves similarly: it flags 70.7\% and 64.9\% of failing attempts, repairs in 17.4\% and 27.9\% of its responses, and solves 3.5\% and 9.3\% of its solved problems only through repair; on ProofNet, it predicts the feedback of invalid programs more accurately than WM8 (block F1 0.49 against 0.29).

\paragraph{Repair without repair supervision.} WM8-NR, which receives no repair examples, never repairs before GRPO. After GRPO, it flags 53.1\% and 39.2\% of failing attempts and repairs in 7.9\% and 5.4\% of its responses. Repair thus emerges during GRPO without repair supervision, but more weakly than with it: only 0.9\% and 2.3\% of the problems WM8-NR solves are solved only through repair. It also has the highest valid-program block F1 of all checkpoints, 0.98 on both benchmarks.

The repair rates count responses with at least two attempts and do not check that each earlier attempt fails; the share of problems solved only through repair is the measure that ties repair to success.

\begin{table}[!htbp]
\caption{Accuracy of the predicted feedback (without informal reasoning), for all, valid, and invalid programs. Each score is the mean per-program F1 of Appendix~\ref{app:feedback-quality}: block, position-anchored, and token F1.}
\label{tab:feedback-quality}
\centering\small
\setlength{\tabcolsep}{4pt}
\begin{tabular}{@{}llrrrrrr@{}}
\toprule
& & \multicolumn{3}{c}{miniF2F} & \multicolumn{3}{c}{ProofNet} \\
\cmidrule(lr){3-5}\cmidrule(l){6-8}
Checkpoint & Programs & Block & Position & Token & Block & Position & Token \\
\midrule
WM8, before GRPO & All & 0.7995 & 0.7988 & 0.8239 & 0.3189 & 0.3187 & 0.4358 \\
 & Valid & 0.9784 & 0.9784 & 0.9957 & 0.9447 & 0.9447 & 0.9921 \\
 & Invalid & 0.5383 & 0.5366 & 0.5732 & 0.2625 & 0.2623 & 0.3857 \\
\midrule
WM8, after GRPO & All & 0.8094 & 0.8077 & 0.7884 & 0.3188 & 0.3188 & 0.4637 \\
 & Valid & 0.9661 & 0.9661 & 0.9894 & 0.9485 & 0.9485 & 0.9950 \\
 & Invalid & 0.7228 & 0.7201 & 0.6773 & 0.2906 & 0.2905 & 0.4398 \\
\midrule
WM4, after GRPO & All & 0.8057 & 0.8043 & 0.7937 & 0.5014 & 0.4989 & 0.5772 \\
 & Valid & 0.9693 & 0.9693 & 0.9833 & 0.9692 & 0.9692 & 0.9934 \\
 & Invalid & 0.7210 & 0.7189 & 0.6955 & 0.4874 & 0.4849 & 0.5647 \\
\midrule
WM8-NR, after GRPO & All & 0.8211 & 0.8204 & 0.8056 & 0.3177 & 0.3176 & 0.4681 \\
 & Valid & 0.9837 & 0.9837 & 0.9937 & 0.9762 & 0.9762 & 0.9980 \\
 & Invalid & 0.6823 & 0.6810 & 0.6450 & 0.2863 & 0.2862 & 0.4428 \\
\bottomrule
\end{tabular}
\end{table}

\begin{table}[!htbp]
\caption{Error-presence detection per attempt (Appendix~\ref{app:feedback-quality}), in percent: precision, recall, accuracy, and F1.}
\label{tab:error-presence}
\centering\small
\setlength{\tabcolsep}{4pt}
\begin{tabular}{@{}lrrrrrrrr@{}}
\toprule
& \multicolumn{4}{c}{miniF2F} & \multicolumn{4}{c}{ProofNet} \\
\cmidrule(lr){2-5}\cmidrule(l){6-9}
Checkpoint & Prec. & Rec. & Acc. & F1 & Prec. & Rec. & Acc. & F1 \\
\midrule
WM8, before GRPO & 100.00 & 3.27 & 60.67 & 6.33 & 100.00 & 0.62 & 8.82 & 1.22 \\
WM8, after GRPO & 98.51 & 70.59 & 80.37 & 82.25 & 100.00 & 58.65 & 60.42 & 73.93 \\
WM4, after GRPO & 98.17 & 70.71 & 79.84 & 82.21 & 100.00 & 64.87 & 65.89 & 78.69 \\
WM8-NR, after GRPO & 100.00 & 53.06 & 74.68 & 69.34 & 100.00 & 39.15 & 41.92 & 56.27 \\
\bottomrule
\end{tabular}
\end{table}

\begin{table}[!htbp]
\caption{Repair across checkpoints, in a separate evaluation run with eight samples per problem: the share of responses that repair (at least two attempts), the mean number of attempts per response, and the share of the problems solved in that run that are solved only through repair.}
\label{tab:repair-stats}
\centering\small
\setlength{\tabcolsep}{4pt}
\begin{tabular}{@{}lrrrrrr@{}}
\toprule
& \multicolumn{3}{c}{miniF2F} & \multicolumn{3}{c}{ProofNet} \\
\cmidrule(lr){2-4}\cmidrule(l){5-7}
Checkpoint & Repair (\%) & Attempts & Only repair (\%) & Repair (\%) & Attempts & Only repair (\%) \\
\midrule
WM8, before GRPO & 0.44 & 1.01 & 0.00 & 0.27 & 1.01 & 0.00 \\
WM8-NR, before GRPO & 0.00 & 1.00 & 0.00 & 0.00 & 1.00 & 0.00 \\
\midrule
WM8, after GRPO & 18.34 & 1.84 & 4.32 & 22.57 & 2.23 & 7.69 \\
WM4, after GRPO & 17.39 & 1.89 & 3.51 & 27.86 & 2.69 & 9.26 \\
WM8-NR, after GRPO & 7.86 & 1.40 & 0.88 & 5.42 & 1.68 & 2.27 \\
\bottomrule
\end{tabular}
\end{table}

\FloatBarrier
\subsection{GPU generation time}
\label{app:gpu-runtime}

Section~\ref{sec:matched-gpu-runtime} compares provers at the GPU generation time that WM8 after GRPO needs for 32 samples per problem. To measure generation time, we run one problem at a time on one H100 GPU. For each prover, vLLM decodes 32 samples together in a single request, with the sampling settings of Appendix~\ref{app:protocol}. A problem's GPU time is the wall-clock time from sending the request until its last sample finishes, including prefill, decoding, and speculation overhead. It is measured directly, not estimated from token counts.

All provers use n-gram speculative decoding. The decoder drafts continuations from earlier occurrences of the same token sequence and checks each draft in one forward pass. Feedback often repeats hypotheses and goals, so its drafts are accepted more often. WM8's tactic tokens require 1.26 times as many forward passes per token as its feedback tokens on miniF2F and 1.34 times as many on ProofNet. Speculative decoding speeds up S8 generation by $3.1\times$ on miniF2F and $3.4\times$ on ProofNet after GRPO, and by $4.7\times$ and $7.7\times$ before GRPO.

The 32 samples of WM8 take 47.4 GPU-seconds per problem on average on miniF2F and 66.0 on ProofNet, that is, 1.48 and 2.06 GPU-seconds per sample. A sample of S8 takes 0.25 and 0.50 GPU-seconds after GRPO, and 0.65 and 0.54 before GRPO. Dividing WM8's budget by a prover's unrounded cost per sample gives that prover's number of samples per problem in Table~\ref{tab:matched-gpu-runtime}. Pass rates at these sample counts use the standard unbiased pass@$k$ estimator, and the confidence intervals come from a paired bootstrap over problems. The budget counts GPU generation time, not Lean verification time.

\FloatBarrier
\section{Training examples}
\label{app:examples}

This appendix presents training examples: the SFT prompts and targets of the standard and world-model provers, repair examples, further annotated excerpts, the teacher-generated informal-reasoning annotations of Appendix~\ref{app:annotation}, and the prompts and targets of the reasoning stage (Section~\ref{sec:reasoning}).

\subsection{SFT prompts and targets}
\label{app:sft-examples}

Every supervised example is a prompt followed by a target and the end-of-text token, with no chat template. Both provers share the base prompt; only its last sentence differs. For the direct example below, a Goedel-Pset-v1 problem, the standard prover's prompt is
\begin{lstlisting}[style=sft]
Solve the following problem with Lean 4 code and explanatory comments:

```lean4
import Mathlib
import Aesop

set_option maxHeartbeats 0

open BigOperators Real Nat Topology Rat


 /-A vat of orange juice was some pints. If you wanted to pour the vat into five glasses with the same amount in each glass, and there would be 30 pints in each glass, how many pints were in the vat?-/ 
theorem lean_workbook_plus_41504 (x : ℝ) (hx : x = 30 * 5) : x = 150   := by sorry
```

Replace every sorry statement with an appropriate proof. Provide a complete solution in the lean4 code block.
\end{lstlisting}
\needspace{5\baselineskip}\noindent and the world-model prover's prompt ends instead with
\begin{lstlisting}[style=sft]
Replace every sorry statement with an appropriate proof. Provide a complete solution in the lean4 code block, annotated with Lean 4 compiler feedback blocks in the form `/- <feedback> ... </feedback> -/` at the appropriate locations.
\end{lstlisting}
\needspace{5\baselineskip}\noindent The standard target is the verified proof (the header lines repeat those of the prompt and are abbreviated here):
\begin{lstlisting}[style=sft]
The complete typechecked Lean 4 proof is:

```lean4
<imports and options as in the prompt>

theorem lean_workbook_plus_41504 (x : ℝ) (hx : x = 30 * 5) : x = 150   := by 
  rw [hx]
  linarith
```
\end{lstlisting}
The world-model target is the same proof with Lean's feedback blocks, so the model learns to predict both the tactics and the states between them:
\begin{lstlisting}[style=sft]
Here is the complete Lean 4 proof annotated with Lean 4 compiler feedback blocks:

```lean4
<imports and options as in the prompt>

theorem lean_workbook_plus_41504 (x : ℝ) (hx : x = 30 * 5) : x = 150   := by 
  /- <feedback>
  -- proof state:
  x : ℝ
  hx : x = 30 * 5
  ⊢ x = 150
  </feedback> -/
  rw [hx]
  /- <feedback>
  -- proof state:
  ⊢ 30 * 5 = 150
  </feedback> -/
  linarith
```
\end{lstlisting}

\subsection{Repair examples}
\label{app:repair-examples}

A repair prompt appends a failed attempt to the base prompt for the same problem; the example below is from APRIL. For the standard prover, the failed attempt appears annotated by Lean, including its error block, and the target is the clean corrected proof:

\needspace{6\baselineskip}\noindent{\small\textbf{Standard prover: repair prompt (continuation after the instruction)}}\par\vspace{1pt}
\begin{lstlisting}[style=sft]
The complete typechecked Lean 4 proof is:

```lean4
import Mathlib

theorem number_theory_254098 : 2222^5555 + 5555^2222 ≡ 0 [MOD 7] := by 
  /- <feedback>
  -- proof state:
  ⊢ 2222 ^ 5555 + 5555 ^ 2222 ≡ 0 [MOD 7]
  </feedback> -/
  linarith [Nat.ModEq]
  /- <feedback>
  -- type: error, msg: linarith failed to find a contradiction
  ⊢ False
  failed
  </feedback> -/
```
\end{lstlisting}
\needspace{6\baselineskip}\noindent{\small\textbf{Standard prover: repair target}}\par\vspace{1pt}
\begin{lstlisting}[style=sft]
The corrected Lean 4 proof is:

```lean4
import Mathlib

theorem number_theory_254098 : 2222^5555 + 5555^2222 ≡ 0 [MOD 7] := by 

  norm_num [Nat.ModEq]
```
\end{lstlisting}
For the world-model prover, the prompt continues with the failed attempt only through its failing line, so the error block is not given; the target begins with that error block, closes the code fence, and continues with the corrected annotated proof. This trains the world-model prover to predict Lean's diagnosis before revising the proof, supporting self-repair without intermediate Lean calls, whereas the standard prover learns to revise a proof given Lean's diagnosis:

\needspace{6\baselineskip}\noindent{\small\textbf{World-model prover: repair prompt (continuation after the instruction)}}\par\vspace{1pt}
\begin{lstlisting}[style=sft]
Here is the complete Lean 4 proof annotated with Lean 4 compiler feedback blocks:

```lean4
import Mathlib

theorem number_theory_254098 : 2222^5555 + 5555^2222 ≡ 0 [MOD 7] := by 
  /- <feedback>
  -- proof state:
  ⊢ 2222 ^ 5555 + 5555 ^ 2222 ≡ 0 [MOD 7]
  </feedback> -/
  linarith [Nat.ModEq]
\end{lstlisting}
\needspace{6\baselineskip}\noindent{\small\textbf{World-model prover: repair target}}\par\vspace{1pt}
\begin{lstlisting}[style=sft]
  /- <feedback>
  -- type: error, msg: linarith failed to find a contradiction
  ⊢ False
  failed
  </feedback> -/
```

Here is the corrected Lean 4 proof annotated with Lean 4 compiler feedback blocks:

```lean4
import Mathlib

theorem number_theory_254098 : 2222^5555 + 5555^2222 ≡ 0 [MOD 7] := by 
  /- <feedback>
  -- proof state:
  ⊢ 2222 ^ 5555 + 5555 ^ 2222 ≡ 0 [MOD 7]
  </feedback> -/
  norm_num [Nat.ModEq]
```
\end{lstlisting}
Repair histories with several failed attempts (up to five) chain the attempts in the prompt in the same way: the standard prompt lists each annotated attempt, later ones under ``The corrected Lean 4 proof is:''; the world-model prompt closes each earlier attempt with its error block and introduces the next under the corrected-proof header.

\subsection{Annotated excerpts}
\label{app:annotated-excerpts}
Figure~\ref{fig:annotated-examples} shows excerpts from two more world-model training examples: an accepted proof whose later state blocks omit unchanged hypotheses and mark a rewritten one, and a repair example whose error block combines an informational message with two errors for the failing line.

\begin{figure}[!t]
\centering
\lstdefinestyle{annotated}{basicstyle=\ttfamily\fontsize{7.3}{8.3}\selectfont,frame=single,rulecolor=\color{figureborder},
  backgroundcolor=\color{figurelight},xleftmargin=5pt,xrightmargin=5pt,framexleftmargin=3pt,aboveskip=2pt,belowskip=2pt,
  breaklines=false,columns=fullflexible,keepspaces=true,showstringspaces=false,upquote=true,
  literate={ℕ}{{$\mathbb{N}$}}1 {ℂ}{{$\mathbb{C}$}}1 {⊢}{{$\vdash$}}1 {∧}{{$\land$}}1 {→}{{$\rightarrow$}}1 {⟨}{{$\langle$}}1 {⟩}{{$\rangle$}}1 {₁}{{$_1$}}1 {₂}{{$_2$}}1 {₃}{{$_3$}}1,
  moredelim=[s][\color{feedbackink}]{/-}{-/}}
\colorlet{feedbackinkdummy}{feedbackink}
\begin{minipage}{\textwidth}
\noindent\small\textbf{(a) Accepted proof: state blocks with omitted, new, and changed hypotheses}\par\vspace{1pt}
\begin{lstlisting}[style=annotated]
theorem lean_workbook_plus_78827 (current additional total : ℕ) :
    current + additional = total → current = 212 ∧ additional = 68 →
    total = 280   := by
  /- <feedback>
  -- proof state:
  current : ℕ
  additional : ℕ
  total : ℕ
  ⊢ current + additional = total → current = 212 ∧ additional = 68 → total = 280
  </feedback> -/
  rintro h₁ ⟨h₂, h₃⟩
  /- <feedback>
  -- proof state:
  h₁ : current + additional = total
  h₂ : current = 212
  h₃ : additional = 68
  case intro
  ⊢ total = 280
  </feedback> -/
  rw [h₂, h₃] at h₁
  /- <feedback>
  -- proof state:
  h₁ : 212 + 68 = total (was current + additional = total)
  case intro
  ⊢ total = 280
  </feedback> -/
  linarith
\end{lstlisting}
\vspace{3pt}
\noindent\small\textbf{(b) Repair example, end of the prompt}\par\vspace{1pt}
\begin{lstlisting}[style=annotated]
theorem algebra_12691 : (4 - 5 * .I : ℂ) * (-5 + 5 * .I) = 5 + 45 * .I := by
  /- <feedback>
  -- proof state:
  ⊢ (4 - 5 * Complex.I) * (-5 + 5 * Complex.I) = 5 + 45 * Complex.I
  </feedback> -/
  ring [Complex.ext_iff, Complex.I_mul_I]
\end{lstlisting}
\vspace{2pt}
\noindent\small\textbf{(b) Repair example, training target}\par\vspace{1pt}
\begin{lstlisting}[style=annotated]
  /- <feedback>
  -- type: info, msg: Try this: ring_nf
  -- type: error, msg: unsolved goals
  ⊢ -20 + (Complex.I * 45 - Complex.I ^ 2 * 25) = 5 + Complex.I * 45
  -- type: error, msg: unexpected token '['; expected command
  </feedback> -/
```

Here is the corrected Lean 4 proof annotated with Lean 4 compiler feedback blocks:

```lean4
theorem algebra_12691 : (4 - 5 * .I : ℂ) * (-5 + 5 * .I) = 5 + 45 * .I := by
  /- <feedback>
  -- proof state:
  ⊢ (4 - 5 * Complex.I) * (-5 + 5 * Complex.I) = 5 + 45 * Complex.I
  </feedback> -/
  simp [Complex.ext_iff, Complex.I_mul_I]
  /- <feedback>
  -- proof state:
  ⊢ -(4 * 5) + 5 * 5 = 5 ∧ 4 * 5 + 5 * 5 = 45
  </feedback> -/
  all_goals norm_num
```<|endoftext|>
\end{lstlisting}
\end{minipage}
\small
\caption{\textbf{Verbatim excerpts from two world-model training examples.}
(a)~An accepted proof from our iterative proof collection: block~2 omits the unchanged \texttt{current}, \texttt{additional}, and \texttt{total} and adds the new \texttt{h₁}--\texttt{h₃} and \texttt{case intro}; block~3 prints only the rewritten \texttt{h₁} among the hypotheses, with its old type in \texttt{(was ...)}; no terminal \texttt{no goals} block follows \texttt{linarith}.
(b)~A repair example derived from APRIL, in the format of Appendix~\ref{app:repair-examples}: the error block of the failing \texttt{ring [...]} combines Lean's info suggestion with two errors.
Within the excerpts, only header lines (\texttt{import}, \texttt{set\_option}, \texttt{open}) are removed and (a)'s signature is wrapped.}
\label{fig:annotated-examples}
\end{figure}

\normalsize

\FloatBarrier
\subsection{Teacher-generated reasoning annotations}
\label{app:annotation-examples}

The two examples below come from the training data: a direct proof and a two-attempt repair history. The Lean code and the error message are shown as is. The teacher's reasoning is reproduced with its wording and section structure unchanged, but its Markdown and \LaTeX{} markup is rendered for readability.

\noindent{\small\textbf{Direct example: verified proof supplied to the annotator}}\par\vspace{1pt}
\begin{lstlisting}[style=prose]
import Mathlib
import Aesop

set_option maxHeartbeats 0

open BigOperators Real Nat Topology Rat


theorem candy_sum : 28 + 42 + 63 = 133 := by
  -- First add the first two numbers (28 + 42)
  have h1 : 28 + 42 = 70 := by
  -- begin proof
    norm_num
  -- end proof

  -- Then add the result to 63
  have h2 : 70 + 63 = 133 := by
  -- begin proof
    norm_num
  -- end proof

  -- Combine the steps to prove the final result
  have h3 : 28 + 42 + 63 = 70 + 63 := by
  -- begin proof
    rw [h1]
  -- end proof

  -- Complete the proof
  calc
    28 + 42 + 63 = 70 + 63 := h3
    _ = 133  := h2
\end{lstlisting}

\begin{reasoningbox}{Direct example: generated reasoning}
\par\medskip\noindent\textbf{[Problem Restatement]}\par\nopagebreak\smallskip

Show that the total of three numbers, \(28\), \(42\), and \(63\), is \(133\):

\[
28+42+63=133.
\]

\par\medskip\noindent\textbf{[Useful Observations]}\par\nopagebreak\smallskip

\begin{itemize}
\item The expression is a straightforward addition problem, so it is natural to evaluate it in smaller stages.
\item The first two numbers have a convenient sum:
\[
28+42=70.
\]
Reaching \(70\) makes the remaining addition especially simple.
\item After replacing \(28+42\) by \(70\), the goal becomes
\[
70+63=133.
\]
\item These two elementary arithmetic facts completely determine the result.
\end{itemize}

\par\medskip\noindent\textbf{[Reasoning Path]}\par\nopagebreak\smallskip

To calculate the sum \(28+42+63\), begin with the first two addends. This is a natural grouping because \(28\) and \(42\) combine neatly:

\[
28+42=70.
\]

Thus the original expression can be rewritten without changing its value:

\[
28+42+63=70+63.
\]

Now only one addition remains. Adding \(63\) to \(70\) gives

\[
70+63=133.
\]

Since the original sum is equal to \(70+63\), and \(70+63\) is equal to \(133\), it follows that the original sum is \(133\).

\par\medskip\noindent\textbf{[Key Derivation]}\par\nopagebreak\smallskip

\[
\begin{aligned}
28+42+63
&=70+63 &&\text{because } 28+42=70,\\
&=133 &&\text{because } 70+63=133.
\end{aligned}
\]

Therefore,

\[
28+42+63=133.
\]

\par\medskip\noindent\textbf{[Proof Type]}\par\nopagebreak\smallskip

Direct proof by evaluating the sum in two stages.

\par\medskip\noindent\textbf{[Formal Anchors]}\par\nopagebreak\smallskip

The verified proof records the two arithmetic facts and then rewrites the larger expression using the first one:

\begin{lstlisting}[style=inner]
have h1 : 28 + 42 = 70 := by norm_num
have h2 : 70 + 63 = 133 := by norm_num
\end{lstlisting}

The final calculation chains the rewrite and the remaining addition:

\begin{lstlisting}[style=inner]
calc
  28 + 42 + 63 = 70 + 63 := h3
  _ = 133 := h2
\end{lstlisting}

\par\medskip\noindent\textbf{[Final Solution]}\par\nopagebreak\smallskip

First compute the sum of the first two numbers:

\[
28+42=70.
\]

Substituting this into the full expression gives

\[
28+42+63=70+63.
\]

Finally,

\[
70+63=133.
\]

Hence,

\[
\boxed{28+42+63=133}.
\]
\end{reasoningbox}

\noindent{\small\textbf{Repair example (uw-math-ai/APRIL): first attempt and its error message}}\par\vspace{1pt}
\begin{lstlisting}[style=prose]
import Mathlib

/- Prove that for any integer $n$ the number $n (n^2 + 5)$ is divisible by $6$. -/
theorem number_theory_47061 (n : ℤ) : 6 ∣ n * (n ^ 2 + 5) := by
  refine Int.dvd_of_emod_eq_zero
-- type: error, msg: type mismatch
    Int.dvd_of_emod_eq_zero
  has type
    ?m.406 % ?m.405 = 0 → ?m.405 ∣ ?m.406 : Prop
  but is expected to have type
    6 ∣ n * (n ^ 2 + 5) : Prop
\end{lstlisting}

\begin{reasoningbox}{Repair example: first segment, written for the first attempt}
\par\medskip\noindent\textbf{[Problem Restatement]}\par\nopagebreak\smallskip

For every integer \(n\), prove that
\[
6 \mid n(n^2+5).
\]
Equivalently, we must show that the product is divisible by both \(2\) and \(3\).

\par\medskip\noindent\textbf{[Useful Observations]}\par\nopagebreak\smallskip

\begin{itemize}
\item Since \(6=2\cdot 3\) and \(2,3\) are coprime, it is natural to establish divisibility by \(2\) and by \(3\) separately.
\item Modulo \(2\), every integer satisfies \(n^2\equiv n\). Thus
\[
n^2+5\equiv n+1\pmod 2,
\]
so the product is congruent to \(n(n+1)\), the product of consecutive integers.
\item Modulo \(3\), the possible residues of an integer are \(0,1,2\), and their squares are congruent to \(0,1,1\). Hence \(n^2+5\equiv n^2+2\) is divisible by \(3\) whenever \(n\not\equiv0\pmod3\). If \(n\equiv0\pmod3\), the leading factor \(n\) already supplies the divisibility.
\item The expression \(n(n^2+5)\) is therefore arranged so that parity comes from consecutive factors, while divisibility by \(3\) comes from the three residue classes.
\end{itemize}

\par\medskip\noindent\textbf{[Reasoning Path]}\par\nopagebreak\smallskip

To prove divisibility by \(6\), first examine the parity of the expression. The number \(5\) is odd, so \(n^2+5\) has opposite parity from \(n^2\), and \(n^2\) has the same parity as \(n\). Therefore \(n\) and \(n^2+5\) always have opposite parity. One of the two factors is even, which proves that their product is divisible by \(2\).

For divisibility by \(3\), classify \(n\) according to its residue modulo \(3\). This is a particularly natural choice because the quadratic term \(n^2\) has only two possible values modulo \(3\): \(0\) for multiples of \(3\), and \(1\) otherwise.

If \(n\equiv0\pmod3\), then \(n\) itself is divisible by \(3\), so the whole product is divisible by \(3\).

If \(n\equiv1\) or \(2\pmod3\), then \(n^2\equiv1\pmod3\). Hence
\[
n^2+5\equiv1+5=6\equiv0\pmod3.
\]
In these cases the second factor is divisible by \(3\). Thus, in every residue class, one of the factors contributes a factor of \(3\).

We have now shown that \(2\) divides the product and that \(3\) divides the product. Since these divisors are coprime, their product \(6\) divides the product.

\par\medskip\noindent\textbf{[Key Derivation]}\par\nopagebreak\smallskip

For parity:
\[
n^2\equiv n\pmod2,
\]
so
\[
n^2+5\equiv n+1\pmod2.
\]
Therefore
\[
n(n^2+5)\equiv n(n+1)\equiv0\pmod2.
\]

For divisibility by \(3\):

\[
n\equiv0\pmod3 \quad\Longrightarrow\quad 3\mid n,
\]
while
\[
n\equiv\pm1\pmod3
\quad\Longrightarrow\quad
n^2\equiv1\pmod3
\quad\Longrightarrow\quad
n^2+5\equiv6\equiv0\pmod3.
\]
Hence
\[
3\mid n(n^2+5).
\]

Combining these:
\[
2\mid n(n^2+5),\qquad 3\mid n(n^2+5),
\]
and therefore
\[
6\mid n(n^2+5).
\]

\par\medskip\noindent\textbf{[Proof Type]}\par\nopagebreak\smallskip

Direct modular-arithmetic proof, using divisibility by the coprime factors \(2\) and \(3\).

\par\medskip\noindent\textbf{[Formal Anchors]}\par\nopagebreak\smallskip

The formal proof begins by reducing divisibility by \(6\) to a remainder calculation:

\begin{lstlisting}[style=inner]
refine Int.dvd_of_emod_eq_zero
\end{lstlisting}

The mathematical content of the resulting goal is precisely that
\[
n(n^2+5)\equiv0\pmod6,
\]
which follows from the separate congruence arguments modulo \(2\) and modulo \(3\).

\par\medskip\noindent\textbf{[Final Solution]}\par\nopagebreak\smallskip

Let
\[
N=n(n^2+5).
\]
We show that \(2\mid N\) and \(3\mid N\).

Modulo \(2\), we have \(n^2\equiv n\), and \(5\equiv1\), so
\[
n^2+5\equiv n+1\pmod2.
\]
Thus
\[
N\equiv n(n+1)\equiv0\pmod2,
\]
because one of two consecutive integers is even.

Now consider modulo \(3\). If \(3\mid n\), then certainly \(3\mid N\). Otherwise \(n\equiv\pm1\pmod3\), so \(n^2\equiv1\pmod3\). Consequently,
\[
n^2+5\equiv1+5=6\equiv0\pmod3,
\]
and again \(3\mid N\).

Therefore \(N\) is divisible by both \(2\) and \(3\). Since \(2\) and \(3\) are coprime, \(6\mid N\). Hence
\[
\boxed{6\mid n(n^2+5)}.
\]
\end{reasoningbox}

\noindent{\small\textbf{Repair example: second attempt (verified)}}\par\vspace{1pt}
\begin{lstlisting}[style=prose]
import Mathlib

/- Prove that for any integer $n$ the number $n (n^2 + 5)$ is divisible by $6$. -/
theorem number_theory_47061 (n : ℤ) : 6 ∣ n * (n ^ 2 + 5) := by
  apply Int.dvd_of_emod_eq_zero
  have h : n % 6 = 0 ∨ n % 6 = 1 ∨ n % 6 = 2 ∨ n % 6 = 3 ∨ n % 6 = 4 ∨ n % 6 = 5 := by omega
  rcases h with (h | h | h | h | h | h) <;> simp [h, pow_two, Int.mul_emod, Int.add_emod]
\end{lstlisting}

\begin{reasoningbox}{Repair example: repair segment}
\par\medskip\noindent\textbf{[Error Analysis]}\par\nopagebreak\smallskip

The lemma application was rejected because \texttt{Int.dvd\_of\_emod\_eq\_zero} is an implication: it needs a proof that the target expression has remainder \(0\) modulo \(6\). Using \texttt{refine} without supplying that premise asked Lean to treat the lemma itself as a completed proof of divisibility, rather than to apply it and create its remainder goal.

So the right entry point is \texttt{apply Int.dvd\_of\_emod\_eq\_zero}. This converts the divisibility statement into the concrete modular claim
\[
n(n^2+5)\bmod 6=0.
\]

\par\medskip\noindent\textbf{[Revised Reasoning]}\par\nopagebreak\smallskip

Rather than separately assemble the factors \(2\) and \(3\), we can work directly modulo \(6\). Every integer has one of the six remainders
\[
0,1,2,3,4,5
\]
when divided by \(6\). The \texttt{omega} tactic can establish this exhaustive classification for \texttt{n \% 6}.

For each residue, substitute the corresponding value of \texttt{n \% 6} into the remainder of the expression. Modular reduction respects multiplication and addition, and rewriting \(n^2\) as \texttt{n * n} makes the arithmetic normalization straightforward. In every one of the six cases, the remainder of
\[
n(n^2+5)
\]
is \(0\) modulo \(6\).

This directly supplies the premise required by \texttt{Int.dvd\_of\_emod\_eq\_zero}, so the desired divisibility follows.

\par\medskip\noindent\textbf{[Updated Proof Plan]}\par\nopagebreak\smallskip

\begin{enumerate}
\item Apply \texttt{Int.dvd\_of\_emod\_eq\_zero} to reduce the goal to remainder \(0\) modulo \(6\).
\item Use \texttt{omega} to split into the six possible values of \texttt{n \% 6}.
\item Simplify each case using modular addition and multiplication rules, with \texttt{pow\_two} exposing the square as a product.
\end{enumerate}
\end{reasoningbox}

\subsection{Reasoning SFT prompts and targets}
\label{app:reasoning-examples}

In the informal-reasoning stage (Section~\ref{sec:reasoning}), the prompt is the base prompt of Appendix~\ref{app:sft-examples} with a longer instruction, and the target places the informal solution before the proof. The two instructions are, for the standard prover and the world-model prover respectively,
\begin{lstlisting}[style=sft]
Replace every sorry statement with an appropriate proof. Before writing any Lean code, give an informal solution with the sections [Problem Restatement], [Useful Observations], [Reasoning Path], [Key Derivation], [Proof Type], [Formal Anchors] and [Final Solution]. Then provide the complete solution in the lean4 code block. If a previous attempt failed, first give [Error Analysis], [Revised Reasoning] and [Updated Proof Plan], then provide the corrected solution.
\end{lstlisting}
\begin{lstlisting}[style=sft]
Replace every sorry statement with an appropriate proof. Before writing any Lean code, give an informal solution with the sections [Problem Restatement], [Useful Observations], [Reasoning Path], [Key Derivation], [Proof Type], [Formal Anchors] and [Final Solution]. Then provide the complete solution in the lean4 code block, annotated with Lean 4 compiler feedback blocks in the form `/- <feedback> ... </feedback> -/` at the appropriate locations. If a previous attempt failed, first give [Error Analysis], [Revised Reasoning] and [Updated Proof Plan], then provide the corrected solution, annotated with Lean 4 compiler feedback blocks in the form `/- <feedback> ... </feedback> -/` at the appropriate locations.
\end{lstlisting}
Below, the reasoning sections are typeset as in Appendix~\ref{app:annotation-examples}; all other text, including every lead-in line and code block, is reproduced verbatim, and each target ends with \texttt{<|endoftext|>} (omitted here).

\paragraph{Direct example.} For a NuminaMath-LEAN problem, the standard prover's prompt is
\begin{lstlisting}[style=sft]
Solve the following problem with Lean 4 code and explanatory comments:

```lean4
import Mathlib

/- Which of the following expressions is equal to 5 ?
(A) $(2 \times 3)^{2}$
(D) $3^{2}-2^{2}$
(B) $3+2^{2}$
(E) $(3+2)^{2}$
(C) $2^{3}-1$ -/
theorem algebra_281960 : 3^2 - 2^2 = 5 := by sorry
```

Replace every sorry statement with an appropriate proof. Before writing any Lean code, give an informal solution with the sections [Problem Restatement], [Useful Observations], [Reasoning Path], [Key Derivation], [Proof Type], [Formal Anchors] and [Final Solution]. Then provide the complete solution in the lean4 code block. If a previous attempt failed, first give [Error Analysis], [Revised Reasoning] and [Updated Proof Plan], then provide the corrected solution.
\end{lstlisting}
and its target is
\begin{reasoningbox}{Standard prover: direct target}
\par\medskip\noindent\textbf{[Problem Restatement]}\par\nopagebreak\smallskip

Show that \(3^2 - 2^2 = 5\).

\par\medskip\noindent\textbf{[Useful Observations]}\par\nopagebreak\smallskip

\begin{itemize}
\item The statement is a direct numerical identity.
\item We only need to evaluate the powers \(3^2\) and \(2^2\), then subtract.
\item Since \(3^2 = 9\) and \(2^2 = 4\), the left-hand side becomes \(9 - 4\), which is \(5\).
\end{itemize}

\par\medskip\noindent\textbf{[Reasoning Path]}\par\nopagebreak\smallskip

The expression \(3^2 - 2^2\) involves only concrete integers, so the natural proof is simply computation. First square each number:

\[
3^2 = 3 \cdot 3 = 9,
\qquad
2^2 = 2 \cdot 2 = 4.
\]

Substituting these values into the original expression gives

\[
3^2 - 2^2 = 9 - 4.
\]

Finally,

\[
9 - 4 = 5.
\]

Thus the claimed equality holds.

\par\medskip\noindent\textbf{[Key Derivation]}\par\nopagebreak\smallskip

\[
3^2 - 2^2
= 9 - 4
= 5.
\]

\par\medskip\noindent\textbf{[Proof Type]}\par\nopagebreak\smallskip

Direct proof by numerical evaluation.

\par\medskip\noindent\textbf{[Formal Anchors]}\par\nopagebreak\smallskip

The Lean proof uses numerical normalization:

\begin{lstlisting}[style=inner]
norm_num
\end{lstlisting}

This checks the arithmetic identity by evaluating the powers and subtraction.

\par\medskip\noindent\textbf{[Final Solution]}\par\nopagebreak\smallskip

We compute directly:

\[
3^2 = 9
\]

and

\[
2^2 = 4.
\]

Therefore,

\[
3^2 - 2^2 = 9 - 4 = 5.
\]

Hence,

\[
3^2 - 2^2 = 5.
\]
\end{reasoningbox}
\begin{lstlisting}[style=sft]
The complete typechecked Lean 4 proof is:

```lean4
import Mathlib

theorem algebra_281960 : 3^2 - 2^2 = 5 := by
  norm_num
```
\end{lstlisting}
The world-model prover's prompt carries the second instruction, and its target repeats the same reasoning sections and then continues with the annotated proof:
\begin{lstlisting}[style=sft]
Here is the complete Lean 4 proof annotated with Lean 4 compiler feedback blocks:

```lean4
import Mathlib

theorem algebra_281960 : 3^2 - 2^2 = 5 := by
  /- <feedback>
  -- proof state:
  ⊢ 3 ^ 2 - 2 ^ 2 = 5
  </feedback> -/
  norm_num
```
\end{lstlisting}

\paragraph{Repair example.} For a problem from the Goedel-Prover-V2 SFT corpus whose first attempt fails, the standard prover's prompt continues, after the instruction, with the reasoning segment written for that attempt and the attempt itself, annotated by Lean:
\begin{lstlisting}[style=sft]
Solve the following problem with Lean 4 code and explanatory comments:

```lean4
import Mathlib
import Aesop

set_option maxHeartbeats 0

open BigOperators Real Nat Topology Rat

theorem frac_ineq_sol {x : ℝ} (hx : x < 0) : (x - 1)/x > 1 := by sorry
```

Replace every sorry statement with an appropriate proof. Before writing any Lean code, give an informal solution with the sections [Problem Restatement], [Useful Observations], [Reasoning Path], [Key Derivation], [Proof Type], [Formal Anchors] and [Final Solution]. Then provide the complete solution in the lean4 code block. If a previous attempt failed, first give [Error Analysis], [Revised Reasoning] and [Updated Proof Plan], then provide the corrected solution.
\end{lstlisting}
\begin{reasoningbox}{Standard prover: repair prompt, reasoning segment of the failed attempt}
\par\medskip\noindent\textbf{[Problem Restatement]}\par\nopagebreak\smallskip

Let \(x\) be a negative real number. Prove that
\[
\frac{x-1}{x}>1.
\]
Because \(x<0\), the denominator is nonzero, so the fraction is well-defined.

\par\medskip\noindent\textbf{[Useful Observations]}\par\nopagebreak\smallskip

\begin{itemize}
\item The numerator differs from the denominator by \(-1\):
\[
x-1=x+(-1).
\]
Dividing by \(x\) therefore suggests rewriting the expression as
\[
\frac{x-1}{x}=1-\frac1x.
\]
\item Since \(x<0\), its reciprocal is also negative:
\[
\frac1x<0.
\]
Consequently,
\[
-\frac1x>0.
\]
\item Thus the original fraction is exactly \(1\) plus a positive quantity. This makes the desired strict inequality immediate.
\item Equivalently, one can compare fractions by multiplying through by \(x\). Since \(x\) is negative, this reverses the inequality direction; the target then reduces to the obvious inequality \(x-1<x\).
\end{itemize}

\par\medskip\noindent\textbf{[Reasoning Path]}\par\nopagebreak\smallskip

The expression \((x-1)/x\) is naturally compared to \(1\), because \(1=x/x\) whenever \(x\neq0\). The hypothesis \(x<0\) guarantees \(x\neq0\), so this comparison is legitimate.

There are two closely related ways to see the key idea. First, split the numerator over the denominator:
\[
\frac{x-1}{x}
=
\frac{x}{x}-\frac1x
=
1-\frac1x.
\]
Now the sign condition becomes decisive. A negative number has a negative reciprocal, so \(1/x<0\). Negating this gives \(-1/x>0\). Hence
\[
1-\frac1x = 1+\left(-\frac1x\right)
\]
is strictly greater than \(1\).

Another useful viewpoint is to start directly from the desired comparison:
\[
\frac{x-1}{x}>1.
\]
Because the denominator \(x\) is negative, multiplying both sides by \(x\) reverses the inequality. Therefore this is equivalent to
\[
x-1<x.
\]
This final inequality holds because subtracting \(1\) from a real number makes it strictly smaller. The special role of the assumption \(x<0\) is precisely that it determines the sign of the denominator and therefore dictates the reversed inequality when clearing fractions.

\par\medskip\noindent\textbf{[Key Derivation]}\par\nopagebreak\smallskip

Since \(x<0\), we have \(x\neq0\). Then
\[
\frac{x-1}{x}>1
\]
is equivalent, after multiplying by the negative number \(x\), to
\[
x-1<1\cdot x.
\]
That is,
\[
x-1<x.
\]
Subtracting \(x\) from both sides gives
\[
-1<0,
\]
which is true. Therefore,
\[
\frac{x-1}{x}>1.
\]
Equivalently, in additive form,
\[
\frac{x-1}{x}
=1-\frac1x
>1
\]
because \(1/x<0\) for \(x<0\).

\par\medskip\noindent\textbf{[Proof Type]}\par\nopagebreak\smallskip

Direct proof using sign-aware inequality manipulation. The denominator is negative, so clearing it reverses the inequality.

\par\medskip\noindent\textbf{[Formal Anchors]}\par\nopagebreak\smallskip

\begin{lstlisting}[style=inner]
have h1 : x ≠ 0 := by linarith
\end{lstlisting}

The central formal comparison uses the negative-denominator division rule:

\begin{lstlisting}[style=inner]
rw [lt_div_iff_of_neg h1]
\end{lstlisting}

This encodes the fact that multiplying an inequality by the negative quantity \(x\) reverses its direction.

\par\medskip\noindent\textbf{[Final Solution]}\par\nopagebreak\smallskip

Since \(x<0\), we have \(x\neq0\). To prove
\[
\frac{x-1}{x}>1,
\]
multiply both sides by \(x\). Because \(x\) is negative, the inequality reverses, so it is enough to show
\[
x-1<x.
\]
This is true since \(-1<0\). Hence
\[
\frac{x-1}{x}>1.
\]
\end{reasoningbox}
\begin{lstlisting}[style=sft]
The complete typechecked Lean 4 proof is:

```lean4
import Mathlib
import Aesop
set_option maxHeartbeats 0
open BigOperators Real Nat Topology Rat

theorem frac_ineq_sol {x : ℝ} (hx : x < 0) : (x - 1)/x > 1 := by
  /- <feedback>
  -- proof state:
  x : ℝ
  hx : x < 0
  ⊢ (x - 1) / x > 1
  </feedback> -/
  have h_main : (x - 1)/x > 1 := by
    /- <feedback>
    -- proof state:
    ⊢ (x - 1) / x > 1
    </feedback> -/
    have h1 : x ≠ 0 := by linarith
    -- We need to show that (x - 1)/x > 1
    -- Since x < 0, multiplying both sides by x (a negative number) will reverse the inequality
    /- <feedback>
    -- proof state:
    h1 : x ≠ 0
    ⊢ (x - 1) / x > 1
    </feedback> -/
    have h2 : (x - 1) / x > 1 := by
      -- Use the fact that x < 0 to manipulate the inequality
      /- <feedback>
      -- proof state:
      ⊢ (x - 1) / x > 1
      </feedback> -/
      have h3 : (x - 1) / x = (x - 1) / x := rfl
      /- <feedback>
      -- proof state:
      h3 : (x - 1) / x = (x - 1) / x
      ⊢ (x - 1) / x > 1
      </feedback> -/
      rw [h3]
      -- Use the division inequality to compare (x - 1)/x with 1
      /- <feedback>
      -- proof state:
      ⊢ (x - 1) / x > 1
      </feedback> -/
      rw [gt_iff_lt]
      /- <feedback>
      -- proof state:
      ⊢ 1 < (x - 1) / x
      </feedback> -/
      rw [lt_div_iff_of_neg h1]
      /- <feedback>
      -- type: error, msg: application type mismatch
        lt_div_iff_of_neg h1
      argument
        h1
      has type
        x ≠ 0 : Prop
      but is expected to have type
        x < 0 : Prop
      </feedback> -/
```
\end{lstlisting}
Its target gives the three repair sections and the corrected proof:
\begin{reasoningbox}{Standard prover: repair target}
\par\medskip\noindent\textbf{[Error Analysis]}\par\nopagebreak\smallskip

The division lemma was applied with the wrong kind of hypothesis. The earlier nonzero fact \texttt{h1 : x $\neq$ 0} is useful for ordinary cancellation, but \texttt{lt\_div\_iff\_of\_neg} specifically needs evidence that the denominator is negative. Here that is exactly the original assumption \texttt{hx : x < 0}.

Mathematically, clearing a fraction across a negative denominator is not justified merely by knowing the denominator is nonzero: its sign determines that the inequality reverses. So the correct formal anchor is \texttt{hx}, not \texttt{h1}.

\par\medskip\noindent\textbf{[Revised Reasoning]}\par\nopagebreak\smallskip

We continue with the fraction-comparison route already identified. After changing the target from
\[
\frac{x-1}{x}>1
\]
to its equivalent less-than form, the goal is arranged so that the negative-denominator division rule applies. Since \(x<0\), \texttt{lt\_div\_iff\_of\_neg hx} clears the denominator while reversing the comparison, reducing the statement to
\[
x-1<x.
\]
This is immediate: subtracting \(x\) leaves \(-1<0\). The nonlinear arithmetic solver can finish this elementary real inequality directly from the ordered-ring facts.

Thus the sign hypothesis does all the essential work: it both selects the negative-division lemma and accounts for the reversed direction when comparing the quotient with \(1\).

\par\medskip\noindent\textbf{[Updated Proof Plan]}\par\nopagebreak\smallskip

\begin{enumerate}
\item Derive \texttt{x $\neq$ 0} from negativity for the surrounding fraction setup.
\item Rewrite \texttt{>} as \texttt{<} so the quotient is in the form handled by the division lemma.
\item Use \texttt{lt\_div\_iff\_of\_neg hx}, with the actual negative-denominator hypothesis.
\item Solve the resulting inequality \(x-1<x\) by arithmetic.
\end{enumerate}
\end{reasoningbox}
\begin{lstlisting}[style=sft]
The corrected Lean 4 proof is:

```lean4
import Mathlib
import Aesop
set_option maxHeartbeats 0
open BigOperators Real Nat Topology Rat

theorem frac_ineq_sol {x : ℝ} (hx : x < 0) : (x - 1)/x > 1 := by
  have h_main : (x - 1)/x > 1 := by
    have h1 : x ≠ 0 := by linarith
    -- Use the fact that x < 0 to manipulate the inequality
    have h2 : (x - 1) / x > 1 := by
      -- Use the division inequality to compare (x - 1)/x with 1
      rw [gt_iff_lt]
      rw [lt_div_iff_of_neg hx]
      -- Simplify the inequality (x - 1) < x
      nlinarith
    exact h2
  exact h_main
```
\end{lstlisting}
For the world-model prover, the prompt carries the second instruction and the same reasoning segment, but the failed attempt stops at its failing line:
\begin{lstlisting}[style=sft]
Here is the complete Lean 4 proof annotated with Lean 4 compiler feedback blocks:

```lean4
import Mathlib
import Aesop
set_option maxHeartbeats 0
open BigOperators Real Nat Topology Rat

theorem frac_ineq_sol {x : ℝ} (hx : x < 0) : (x - 1)/x > 1 := by
  /- <feedback>
  -- proof state:
  x : ℝ
  hx : x < 0
  ⊢ (x - 1) / x > 1
  </feedback> -/
  have h_main : (x - 1)/x > 1 := by
    /- <feedback>
    -- proof state:
    ⊢ (x - 1) / x > 1
    </feedback> -/
    have h1 : x ≠ 0 := by linarith
    -- We need to show that (x - 1)/x > 1
    -- Since x < 0, multiplying both sides by x (a negative number) will reverse the inequality
    /- <feedback>
    -- proof state:
    h1 : x ≠ 0
    ⊢ (x - 1) / x > 1
    </feedback> -/
    have h2 : (x - 1) / x > 1 := by
      -- Use the fact that x < 0 to manipulate the inequality
      /- <feedback>
      -- proof state:
      ⊢ (x - 1) / x > 1
      </feedback> -/
      have h3 : (x - 1) / x = (x - 1) / x := rfl
      /- <feedback>
      -- proof state:
      h3 : (x - 1) / x = (x - 1) / x
      ⊢ (x - 1) / x > 1
      </feedback> -/
      rw [h3]
      -- Use the division inequality to compare (x - 1)/x with 1
      /- <feedback>
      -- proof state:
      ⊢ (x - 1) / x > 1
      </feedback> -/
      rw [gt_iff_lt]
      /- <feedback>
      -- proof state:
      ⊢ 1 < (x - 1) / x
      </feedback> -/
      rw [lt_div_iff_of_neg h1]
\end{lstlisting}
The target begins with the error block for that line, closes the code fence, repeats the same three repair sections, and ends with the corrected annotated proof:
\begin{lstlisting}[style=sft]
      /- <feedback>
      -- type: error, msg: application type mismatch
        lt_div_iff_of_neg h1
      argument
        h1
      has type
        x ≠ 0 : Prop
      but is expected to have type
        x < 0 : Prop
      </feedback> -/
```
\end{lstlisting}
\begin{reasoningbox}{World-model prover: repair target (continued)}
\par\medskip\noindent\textbf{[Error Analysis]}\par\nopagebreak\smallskip

The division lemma was applied with the wrong kind of hypothesis. The earlier nonzero fact \texttt{h1 : x $\neq$ 0} is useful for ordinary cancellation, but \texttt{lt\_div\_iff\_of\_neg} specifically needs evidence that the denominator is negative. Here that is exactly the original assumption \texttt{hx : x < 0}.

Mathematically, clearing a fraction across a negative denominator is not justified merely by knowing the denominator is nonzero: its sign determines that the inequality reverses. So the correct formal anchor is \texttt{hx}, not \texttt{h1}.

\par\medskip\noindent\textbf{[Revised Reasoning]}\par\nopagebreak\smallskip

We continue with the fraction-comparison route already identified. After changing the target from
\[
\frac{x-1}{x}>1
\]
to its equivalent less-than form, the goal is arranged so that the negative-denominator division rule applies. Since \(x<0\), \texttt{lt\_div\_iff\_of\_neg hx} clears the denominator while reversing the comparison, reducing the statement to
\[
x-1<x.
\]
This is immediate: subtracting \(x\) leaves \(-1<0\). The nonlinear arithmetic solver can finish this elementary real inequality directly from the ordered-ring facts.

Thus the sign hypothesis does all the essential work: it both selects the negative-division lemma and accounts for the reversed direction when comparing the quotient with \(1\).

\par\medskip\noindent\textbf{[Updated Proof Plan]}\par\nopagebreak\smallskip

\begin{enumerate}
\item Derive \texttt{x $\neq$ 0} from negativity for the surrounding fraction setup.
\item Rewrite \texttt{>} as \texttt{<} so the quotient is in the form handled by the division lemma.
\item Use \texttt{lt\_div\_iff\_of\_neg hx}, with the actual negative-denominator hypothesis.
\item Solve the resulting inequality \(x-1<x\) by arithmetic.
\end{enumerate}
\end{reasoningbox}
\begin{lstlisting}[style=sft]
Here is the corrected Lean 4 proof annotated with Lean 4 compiler feedback blocks:

```lean4
import Mathlib
import Aesop
set_option maxHeartbeats 0
open BigOperators Real Nat Topology Rat

theorem frac_ineq_sol {x : ℝ} (hx : x < 0) : (x - 1)/x > 1 := by
  /- <feedback>
  -- proof state:
  x : ℝ
  hx : x < 0
  ⊢ (x - 1) / x > 1
  </feedback> -/
  have h_main : (x - 1)/x > 1 := by
    /- <feedback>
    -- proof state:
    ⊢ (x - 1) / x > 1
    </feedback> -/
    have h1 : x ≠ 0 := by linarith
    -- Use the fact that x < 0 to manipulate the inequality
    /- <feedback>
    -- proof state:
    h1 : x ≠ 0
    ⊢ (x - 1) / x > 1
    </feedback> -/
    have h2 : (x - 1) / x > 1 := by
      -- Use the division inequality to compare (x - 1)/x with 1
      /- <feedback>
      -- proof state:
      ⊢ (x - 1) / x > 1
      </feedback> -/
      rw [gt_iff_lt]
      /- <feedback>
      -- proof state:
      ⊢ 1 < (x - 1) / x
      </feedback> -/
      rw [lt_div_iff_of_neg hx]
      -- Simplify the inequality (x - 1) < x
      /- <feedback>
      -- proof state:
      ⊢ x - 1 < 1 * x
      </feedback> -/
      nlinarith
    /- <feedback>
    -- proof state:
    h2 : (x - 1) / x > 1
    ⊢ (x - 1) / x > 1
    </feedback> -/
    exact h2
  /- <feedback>
  -- proof state:
  h_main : (x - 1) / x > 1
  ⊢ (x - 1) / x > 1
  </feedback> -/
  exact h_main
```
\end{lstlisting}

\end{document}